%% file: main.tex
\documentclass[10pt,letterpaper]{article}

\input{setup/preamble}
\input{setup/metadata}

\begin{document}
\maketitle

\input{main/00_abstract}
\input{main/10_introduction}
\input{main/30_machine_studying}
\input{main/40_benchmark}
\input{main/50_studying_methods}
\input{main/60_analysis}
\input{main/90_conclusion}
\input{main/99_ack}

\bibliographystyle{unsrtnat}
\AddToHook{cmd/bibitem/before}{\interlinepenalty=10000}
\addtolength{\bibsep}{1.5pt}
\bibliography{references}

\clearpage
\appendix
\input{appendix/expertise}
\input{appendix/examples}
\clearpage
\input{appendix/studying_design}
\input{appendix/hyper}
\input{appendix/sft_validation}
\input{appendix/roles}
\input{appendix/studybench_quant}

\end{document}

%% file: setup/preamble.tex
\PassOptionsToPackage{numbers,sort&compress}{natbib}
\usepackage[preprint]{neurips_2026}
\usepackage[T1]{fontenc}
\usepackage[utf8]{inputenc}
\usepackage{microtype}
\usepackage{amsmath,amssymb,latexsym}
\usepackage{inconsolata}
\usepackage{xcolor}
\usepackage{etoolbox}

\input{math_commands}

\input{tex/packages}

\input{tex/commands}
\input{tex/gadgets/prompt_box}

\usepackage{hyperref}
\input{setup/lab_style}

\input{tex/gadgets/algorithm_style}

%% file: math_commands.tex
\usepackage{amsmath,amsfonts,bm}

\def\eqref#1{equation~\ref{#1}}

\def\1{\bm{1}}

\DeclareMathAlphabet{\mathsfit}{\encodingdefault}{\sfdefault}{m}{sl}
\SetMathAlphabet{\mathsfit}{bold}{\encodingdefault}{\sfdefault}{bx}{n}

%% file: tex/packages.tex
\usepackage{graphicx}
\graphicspath{{figures/}}
\usepackage{url}
\usepackage{fvextra,enumitem}
\usepackage{float}
\usepackage{booktabs}
\usepackage{multirow}
\usepackage{wrapfig}

%% file: tex/gadgets/prompt_box.tex
\usepackage{tcolorbox}
\tcbuselibrary{breakable}

\newtcolorbox[auto counter]{promptbox}[2][]{
  breakable,
  colback=gray!5!white,
  colframe=gray!60!black,
  fontupper=\normalsize,
  arc=4pt,
  boxrule=0.5pt,
  left=6pt, right=6pt,
  top=6pt, bottom=6pt,
  title={\textbf{Prompt \thetcbcounter: #2}},
  label={#1}
}

%% file: setup/lab_style.tex
\usepackage{XCharter}
\usepackage[scaled=1.1]{zlmtt}
\usepackage{changepage}
\usepackage{titlesec}
\usepackage{caption}
\usepackage{fancyhdr}
\usepackage{tabularx}
\usepackage{colortbl}
\definecolor{mitred}{HTML}{750014}
\usepackage{fontawesome5}
\hypersetup{
  colorlinks=true,
  linkcolor=mitred,
  citecolor=mitred,
  urlcolor=mitred,
  filecolor=mitred
}

\makeatletter
\def\@ptsize{1}
\input{size11.clo}
\normalfont\normalsize
\makeatother

\AtBeginDocument{%
  \newgeometry{
    left=2.2cm,right=2.2cm,top=2.54cm,bottom=2.54cm,
    headheight=40pt,headsep=20pt
  }%
  \setlength{\headwidth}{\textwidth}%
  \normalfont\normalsize
  \setlength{\parindent}{0pt}%
  \setlength{\parskip}{0.5\baselineskip}%
  \setlength{\columnsep}{15pt}%
  \setlength{\intextsep}{2pt}%
}

\titleformat{\section}
  {\normalfont\color{black}\bfseries\fontsize{13}{14}\selectfont}
  {\textcolor{mitred}{\thesection.}}{0.5em}{}
\titleformat{name=\section,numberless}
  {\normalfont\color{black}\bfseries\fontsize{13}{14}\selectfont}
  {}{0pt}{}
\titleformat{\subsection}
  {\normalfont\color{black}\normalsize\bfseries}
  {\thesubsection.}{0.5em}{}
\titleformat{\subsubsection}
  {\normalfont\color{black}\normalsize\bfseries\itshape}
  {\thesubsubsection.}{0.5em}{}
\titleformat{\paragraph}[runin]
  {\normalfont\color{black}\normalsize\bfseries}
  {\theparagraph}{1em}{}
\titlespacing*{\section}{0pt}{3ex plus 4pt minus 3pt}{5pt}
\titlespacing*{\subsection}{0pt}{2.5ex plus 3pt minus 2pt}{2pt}
\titlespacing*{\subsubsection}{0pt}{2ex plus 2.5pt minus 1.5pt}{2pt}
\titlespacing*{\paragraph}{0pt}{3.25ex plus 1ex minus 0.2ex}{1em}
\setlist[itemize]{noitemsep}
\setlist[enumerate]{noitemsep}

\renewenvironment{abstract}
  {\par\noindent\textbf{\color{black}Abstract}\par\ignorespaces}
  {\par\bigskip}

\fancypagestyle{plain}{%
  \fancyhf{}%
  \fancyfoot[C]{\normalfont\color{black}\thepage}%
}

\makeatletter
\renewcommand{\maketitle}{%
  \begingroup
  \setlength{\parindent}{0pt}%
  \begin{adjustwidth}{0pt}{24pt}
    \begin{center}
      \vskip5pt
      {\raggedright\normalfont\color{mitred}\bfseries
        \fontsize{22}{24}\selectfont\@title\par}%
      \vskip11pt
      {\raggedright\normalfont\color{black}\bfseries
        \fontsize{10}{12}\selectfont
        \let\lab@savedbreak\\%
        \def\\{\lab@savedbreak\fontsize{9}{11}\selectfont}%
        \@author\par}%
      \vskip-5pt
      \makebox[\linewidth][l]{\color{black}\rule{\textwidth}{1pt}}%
      \vskip10pt
    \end{center}
  \end{adjustwidth}
  \@thanks
  \endgroup
  \thispagestyle{plain}%
}
\renewcommand{\@notice}{}
\makeatother

\newcommand{\paperlinks}{%
  \par\vskip4pt\noindent
  \begin{tabular}{@{}l@{\hspace{6pt}}l@{}}
  \raisebox{-0.17em}{\includegraphics[height=1.05em]{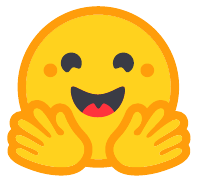}} & \textbf{StudyBench:} \href{\studybenchurl}{\texttt{\small\studybenchtext}}\\
  \faGithub & \textbf{Code:} \ifdefempty{\codeurl}
    {\texttt{\small\codetext}}
    {\href{\codeurl}{\texttt{\small\codetext}}}
  \end{tabular}\par}

%% file: tex/gadgets/algorithm_style.tex
\usepackage{algorithm}
\usepackage[noend]{algpseudocode}

\providecolor{mitred}{HTML}{750014}
\colorlet{algcomment}{gray!70!black}

\floatname{algorithm}{\textbf{Algorithm}}
\algrenewcommand\algorithmicrequire{\textbf{Input:}}
\algrenewcommand\algorithmicensure{\textbf{Output:}}
\algrenewcommand\alglinenumber[1]{{\scriptsize\color{mitred}#1}}
\algrenewcommand\algorithmiccomment[1]{\hfill{\small\itshape\color{algcomment}$\triangleright$~#1}}
\algrenewcommand\algorithmicindent{1.4em}
\algnewcommand{\Break}{\State \textbf{break}}

%% file: setup/metadata.tex
\title{Machine Studying}
\author{%
  Jacob Xiaochen Li\textsuperscript{1},
  Rick Battle\textsuperscript{2},
  Omar Khattab\textsuperscript{1} \\
  \normalfont
  \textsuperscript{1}MIT CSAIL\quad
  \textsuperscript{2}Broadcom
}

\newcommand{\studybenchurl}{https://huggingface.co/datasets/jacobli/StudyBench-v1.0}
\newcommand{\studybenchtext}{huggingface.co/datasets/jacobli/StudyBench-v1.0}
\newcommand{\codeurl}{https://github.com/SeuperHakkerJa/machine-studying}
\newcommand{\codetext}{github.com/SeuperHakkerJa/machine-studying}

%% file: main/00_abstract.tex
\begin{abstract}
We introduce \textbf{Machine Studying}, a problem in which an AI agent \emph{prepares} to work in a novel domain using nothing but a raw \emph{corpus}, and is then tested \emph{open-book}. Agents can always use inference scaling to turn more compute into higher accuracy, so we define their \emph{expertise} as how efficiently they convert such compute into accuracy. But how can we measure expertise in a new domain where human experts are not readily available? We leverage three sources of asymmetry (\emph{information}, \emph{structure}, and \emph{compute}) to automatically build \textsc{StudyBench}, an open-book benchmark for measuring expertise across seven code repositories. We then compare simple approaches to studying (\emph{reading}, \emph{memorization}, \emph{practice}, and \emph{scaffolding}) and find that practice shows the clearest improvement in expertise. Despite that, most of its gains transfer across corpora, suggesting that the agent might largely be learning domain-agnostic open-book skills. Every tested method remains far below the ceiling of \textsc{StudyBench}, leaving Machine Studying an open problem.
\paperlinks

\begin{figure}[H]
\centering
\vspace{3pt}
\includegraphics[width=\linewidth]{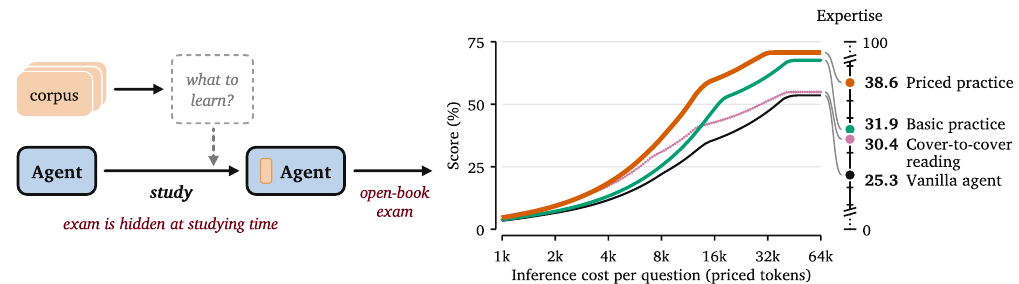}
\caption{\textbf{Machine Studying} asks what agents should learn from a corpus and how they should learn it before any downstream exam is revealed (left). On our open-book exams (right), each curve shows the mean score against inference cost per question across four \textsc{StudyBench} corpora on Qwen3.8-27B. Here, \emph{expertise} (right axis) is the normalized area under the curve from 1k to 64k priced tokens on a logarithmic scale. Notice that it does not directly correspond to the highest achieved score.}
\label{fig:teaser}
\end{figure}
\vspace{-10pt}
\end{abstract}

%% file: main/10_introduction.tex
\section{Introduction}
\label{sec:introduction}
\label{sec:related}

AI agents are increasingly deployed in domains they were never trained on, from rapidly evolving software libraries and emerging scientific disciplines to proprietary systems. Such domains typically arrive as a \emph{declarative corpus}---a code repository, a textbook, or a collection of technical manuals---that also remains accessible to the agent at deployment. Existing work largely sidesteps how an agent should learn directly from nothing but a raw corpus \textit{when that corpus will remain available at test time}. It focuses on speeding up inference-time search so the agent can fetch new information on the fly \citep{lewis2020retrieval,du2026rag}, scaling to longer contexts with efficient attention or test-time state compression \citep{kimiteam2025kimilinearexpressiveefficient,tandon2025end,deepseekai2026deepseekv4}, or compressing the corpus into weights while treating learning a new domain as closed-book memorization~\citep{eyuboglu2025cartridges}.

An idiosyncratic assumption of much continual learning \citep{mccloskey1989catastrophic,kirkpatrick2017overcoming,behrouz2026nested} and modern recursive self-improvement (RSI) \citep{zhang2026darwingodelmachineopenended,zhang2026hyperagents} research is that labeled tasks or interactive simulators for the target domain are readily available.
This reduces entering a new domain to adapting to a given benchmark without catastrophic forgetting \citep{shenfeld2026self,zhang2026agentic,li2026just}, training inside hand-engineered reinforcement learning environments \citep{pan2024training,shao2025dr}, or driving outer-loop optimization directly against ground-truth evaluation feedback \citep{zweiger2025self,agrawal2025gepa,lee2026metaharnessendtoendoptimizationmodel,yuksekgonul2026learningdiscovertesttime}. Consequently, current agents engage with unfamiliar domains in limited and heavily engineered ways.

Learning from a corpus without predefined evaluation is a different problem altogether, as the agent must decide what is worth learning and how to prepare. 
\textbf{We introduce \emph{Machine Studying}, a problem in which an agent autonomously prepares from a declarative corpus before downstream tasks are revealed and retains open-book access at test time}---just as a human engineer who has mastered a coding library could still check the source code.\footnote{This paper builds on our \href{https://jacobxli.com/blog/2026/machine-studying/}{June 2026 blog post}, in which we introduced Machine Studying, our notion of expertise, and an early version of \textsc{StudyBench}.} In this open-book setting, raw accuracy at an unconstrained budget is no longer an adequate measure, since an unstudied agent can spend more compute to improve accuracy, for example by reading files exhaustively before responding. \textbf{What separates an expert from a novice is instead how \emph{efficiently} it converts inference compute into accuracy, which we formalize as \emph{expertise} (Section~\ref{sec:formalism}).} Figure~\ref{fig:teaser} shows what the highest achieved score alone misses. At the highest budget, basic practice scores far higher than cover-to-cover reading, yet the two methods achieve similar expertise across the full frontier.

\begin{figure}[t]
\centering
\includegraphics[width=1\linewidth]{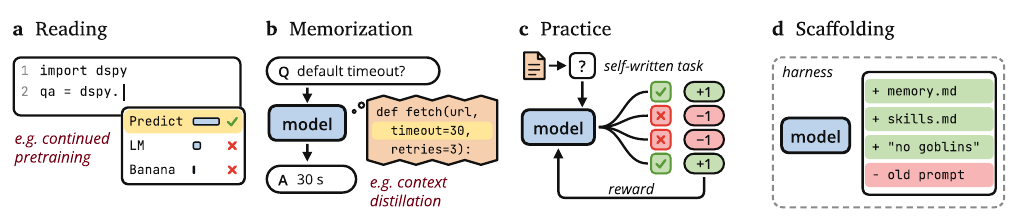}
\caption{\textbf{Four composable mechanisms for studying a corpus.} \textbf{(a)} language-modeling exposure (\emph{reading}), \textbf{(b)} closed-book retention of knowledge state (\emph{memorization}), \textbf{(c)} scored attempts on self-written tasks (\emph{practice}), and \textbf{(d)} external harness artifacts (\emph{scaffolding}).}
\label{fig:studying-families}
\end{figure}

But how should an agent build expertise from a corpus alone?
Research on human learning distinguishes study strategies by how a learner engages with material, contrasting passive rereading and mnemonic rehearsal with external note-taking, self-explanation, and practice testing \citep{kiewra1989review,chi1994eliciting,dunlosky2013improving,chi2014icap,fiorella2023making}.
Likewise, \textbf{we organize corpus-only adaptation into four composable studying approaches: \emph{reading}, \emph{memorization}, \emph{practice}, and \emph{scaffolding} (Figure~\ref{fig:studying-families}).} First, \emph{reading} exposes the model directly to the material, e.g., through next-token prediction over raw or paraphrased documents \citep{gururangan2020don,ibrahim2024simple,yang2025synthetic}. It offers a direct way to build familiarity with domain vocabulary and structure, though passive language modeling does not always yield flexible downstream retrieval \citep{allen2023physics,ovadia2024finetuningretrievalcomparingknowledge} and can impair the model's ability to follow instructions \citep{li2024examining,jindal2024balancing}. Second, \emph{memorization} compresses or distills the effect of conditioning on the corpus into caches or weights \citep{snell2022learning,sun2024learning,li2021prefix,eyuboglu2025cartridges,tandon2025end,zweiger2026fastkvcompactionattention,charakorn2026doc,liu2026shine,asawa2026sieve} so the model can recall facts directly without rereading the files. How much this helps when the corpus remains accessible is unclear.

Third, \emph{practice} learns through trial, feedback, and revision, updating either weights via reinforcement learning \citep{zelikman2022star,pan2024training,shao2025dr,zweiger2025self,shenfeld2026self,hubotter2026reinforcement,zhao2026self} or prompts via reflections \citep{shinn2023reflexion,zhao2024expel,agrawal2025gepa,zhang2026agentic}. Practice lets the agent rehearse open-book search and reasoning directly, provided it can generate useful tasks and reward signals without external supervision. Fourth, \emph{scaffolding} augments the agent's harness, for example with retrieval indices, code graphs \citep{vogel2026codebase}, offline summaries \citep{lin2025sleep}, or repository guides and cheat sheets \citep{suzgun2025dynamic,gloaguen2026agentsmd,li2026skillsbench}.
An agent can combine these four mechanisms just as students read chapters, memorize key facts, solve practice problems, and bring a cheat sheet to an exam.

\begin{figure}[t]
\centering
\includegraphics[width=\linewidth]{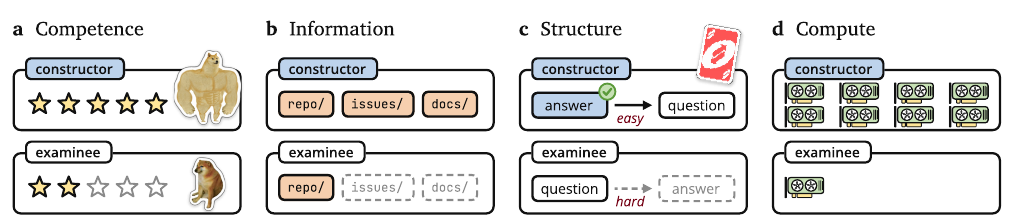}
\caption{\textbf{Four constructor--examinee asymmetries giving a benchmark evaluative authority.} When \textbf{(a)} \emph{competence} asymmetry (human experts or stronger models) is unavailable in a novel domain, trustworthy benchmarks can still be built by composing \textbf{(b)} privileged \emph{information}, \textbf{(c)} forward-to-inverse \emph{structure}, and \textbf{(d)} constructor \emph{compute}.}
\label{fig:asymmetries}
\end{figure}

\phantomsection\label{sec:construction-lit}%
Writing a trustworthy benchmark normally requires an expert: an agent cannot simply write and grade its own exam without special advantage, because any blind spot in answering a question carries over to writing and grading it. We argue that what makes a benchmark trustworthy is the asymmetry between the constructor and the examinee, which makes the former more reliable at producing questions and grading answers than the latter is at answering them  (Figure~\ref{fig:asymmetries}). Most benchmarks rely on \emph{competence asymmetry} (Figure~\ref{fig:asymmetries}a), where humans or stronger models are assumed to possess sufficient task-specific competence to construct and verify evaluation examples \citep{deng2009imagenet,rajpurkar2016squad,tanzer2023benchmark,rein2024gpqa,adams2025longhealth,jackson2025aa,chen2026longbench}, but such experts may not readily exist in a new or proprietary domain.

Without an expert, three other asymmetries remain. First, \emph{information asymmetry} (Figure~\ref{fig:asymmetries}b) gives the constructor privileged context hidden from the examinee, such as reference passages in closed-book QA \citep{li2025autobencher} or corpus metadata stripped from queries \citep{tchuindjo2026obliq}. Second, \emph{structural asymmetry} (Figure~\ref{fig:asymmetries}c) uses tasks that are easier to construct from a known answer than to solve from scratch, such as turning formal specifications or API updates into natural-language questions \citep{jimenez2024swe,liu2024codeupdatearena,liang2025swe,barres2025tau,wei2025browsecomp,zhou2025rulearena,yang2026swe,zuo-etal-2025-planetarium}. Third, \emph{compute asymmetry} (Figure~\ref{fig:asymmetries}d) gives the constructor far more investigative compute per question than the examinee receives at test time \citep{le2020adversarial,kiela2021dynabench,li2025autobencher,phan2025humanity}.
\textbf{We combine information, structural, and compute asymmetries in an automated pipeline to construct questions that separate experts from novices, producing \textsc{StudyBench}, an open-book benchmark of 217 questions across seven code repositories (Section~\ref{sec:benchmark}).}

On \textsc{StudyBench}, we instantiate recipes across the four studying families, using pilot ablations to screen out configurations that performed poorly (Appendix~\ref{app:studying-design}) before evaluating them across four repositories (Sections~\ref{sec:studying-methods}--\ref{sec:analysis}). \textbf{Overall, self-generated practice consistently improves open-book expertise, particularly when rewards account for inference cost.} Most of the gain from practice transfers across codebases, suggesting that the model may learn how to search and use the harness more effectively even on unfamiliar repositories.
Even the best procedures we test score far below the ceiling, leaving Machine Studying an open problem.

%% file: main/30_machine_studying.tex
\newpage
\section{Machine Studying} 
\label{sec:formalism}

\begin{figure}[t]
\centering
\includegraphics[width=\linewidth]{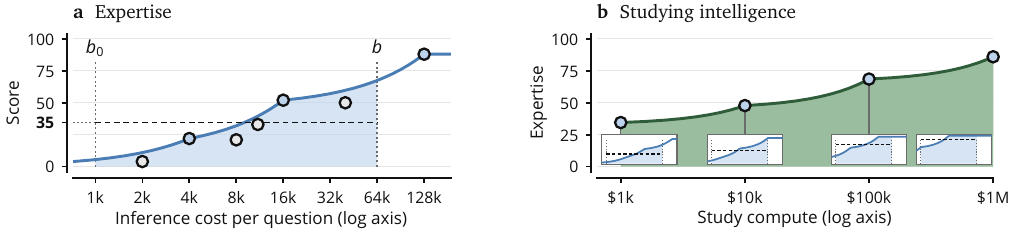}
\caption{\textbf{Each measure is an area divided by a width (illustrative numbers).} \textbf{(a)} \emph{Expertise} is the area under the performance frontier between $b_0$ and $b$, divided by the width of that window on the logarithmic cost axis; here the shaded area gives $\mathcal{E}_b = 35$ (dashed line). Gray points lie below the frontier and do not shape it, while the point beyond $b$ still lifts the frontier inside the window. \textbf{(b)} \emph{Studying intelligence} applies the same recipe one level up. Each point shows the expertise attained at a given study budget. Beneath it we show the corresponding frontier from panel (a). Studying intelligence is the area under the expertise curve divided by the width of the study-compute window.}
\label{fig:expertise-demo}
\end{figure}

\subsection{Formalization}
\label{sec:studying}
An agentic system is defined as a tuple $\Sigma = (\mathbf{M}, \mathbf{H})$, where $\mathbf{M}$ represents the underlying model and $\mathbf{H}$ denotes the harness. Typically, studying a corpus is associated with an intended use. For instance, we typically expect an agent studying a textbook to apply what it learns to new problems. Writing a similar book would call for a different approach. We assume this intended use is known before a studying procedure is designed, so we leave it out of the notation for clarity. Let $\mathbf{C}$ denote a declarative\footnote{The corpus is termed declarative because it is written to describe a domain. Its content may still be procedural, such as instructions for integrating a function or calling an API.} corpus that exceeds the model's context limit, and write $\mathcal{T}_{\mathbf{C}}$ for the distribution over downstream tasks that its intended use implies. Although $\mathbf{C}$ may include worked examples, and the agent may train on them, these examples are not necessarily samples from $\mathcal{T}_{\mathbf{C}}$. A studying procedure $\pi$ refers to any modification that the agent applies to its components before evaluation, without access to the tasks on which it will be evaluated. The agent may generate new material from $\mathbf{C}$, such as notes or synthetic questions, and train on this material. The post-study system is denoted as $\pi(\Sigma, \mathbf{C})$. Our evaluation focuses on how efficiently the system converts inference compute into accuracy, which we define as its expertise $\mathcal{E}(\Sigma; \mathbf{C})$. A studying procedure $\pi$ is considered effective if $\mathcal{E}(\pi(\Sigma, \mathbf{C}); \mathbf{C}) > \mathcal{E}(\Sigma; \mathbf{C})$.

\subsection{Expertise}
\label{sec:expertise}

An agent is evaluated under multiple inference budgets, with each budget producing a measurement comprising the average cost per answer and the average score. The upper envelope of these measurements is obtained by linear interpolation in cost. We call it the performance frontier $\widehat{\mathrm{perf}}(c)$, which represents the maximum average score achievable at an average cost of at most $c$. Since agent performance has been observed to scale roughly log-linearly with test-time compute \citep{wei2025browsecomp}, cost is considered and plotted on a logarithmic scale in this work.

Expertise\footnote{$\Sigma$ and $\mathbf{C}$ are omitted when clear from context.} at budget $b$ is defined as the expected value of the frontier when the cost $c$ is sampled log-uniformly from the window between a lower bound $b_0$ and $b$, or equivalently, as the normalized area under the frontier on a logarithmic axis:
\[
\mathcal{E}_b \;=\; \mathbb{E}_{\,c \,\sim\, \mathrm{LogUniform}(b_0,\, b)} \big[\, \widehat{\mathrm{perf}}(c) \,\big]
\;=\; \underbrace{\frac{1}{\log (b/b_0)}}_{\text{1 / window width}} \;\; \underbrace{\int_{b_0}^{b} \widehat{\mathrm{perf}}(c)\; d\log c}_{\text{area under the frontier}}
\]
Notably, a measurement that costs more than $b$ can influence the frontier below $b$, and consequently the area inside the window, because the frontier interpolates toward it. Attaining the same score at a higher cost makes the frontier rise more slowly toward that measurement, reducing its contribution to the area inside the window. Thus, the budget $b$ determines the extent to which high-cost performance is credited. Appendix~\ref{app:expertise} provides the definition of the performance frontier, a closed-form expression for computing expertise without numerical integration, and worked examples.

\textbf{Studying intelligence.} With expertise defined as a scalar, we define studying intelligence as the efficiency with which an agent converts study-time compute into expertise. Figure~\ref{fig:expertise-demo} illustrates both measures. Our definition aligns with \citet{chollet2019measure}'s view of intelligence as skill-acquisition efficiency.

%% file: main/40_benchmark.tex
\section{Benchmark Construction for Machine Studying}
\label{sec:benchmark}

\begin{figure}[t]
\centering
\includegraphics[width=\linewidth]{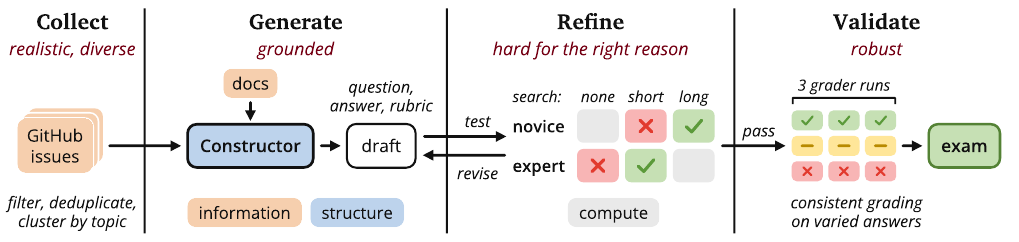}
\caption{The \textsc{StudyBench} construction pipeline has four steps. For a given domain, we first collect GitHub issues, then filter, deduplicate, and cluster them by topic.
Second, we ask an agent, the \mbox{\textsc{Constructor}}, to draft a question, an answer, and a rubric.
Third, we iteratively revise each question until another agent, the \mbox{\textsc{Examinee}}, needs a long search to answer it without guidance (novice) but only a short one with guidance (simulated expert).
Finally,
we keep the question only if applying its rubric repeatedly to the same
answer yields consistent grades. Red text identifies the property each step targets.
The tags at the bottom identify the asymmetries each step uses.}
\label{fig:pipeline}
\end{figure}

This section outlines a scalable, fully automated pipeline for building benchmarks to assess expertise. Given a code repository and associated materials such as documentation and GitHub issues, we seek questions answerable from the code alone that would require extensive search from a novice and only a few lookups from an expert. To do so, we exploit three asymmetries between constructing an exam and taking it: information, structure, and compute (Section~\ref{sec:construction-lit}). The next three subsections describe how we draft, refine, and validate questions after collecting the seed issues (Figure~\ref{fig:pipeline}).

\begin{algorithm}[t]
\caption{\textsc{StudyBench} construction}
\label{alg:construction}
\newcommand{\stepref}[2]{\hfill\mbox{\small\hyperref[#1]{\S\ref*{sec:bench-#2}}}}
\begin{algorithmic}[1]
\Require corpus $\mathbf{C}$, seed issues, target size $N$, max revisions $T$
\Ensure validated benchmark $\mathcal{B}$
\State $\mathcal{B} \gets \emptyset$
\While{$|\mathcal{B}| < N$}
  \State $d \gets \textsc{Draft}(\mathbf{C},\, \text{seed issues})$ \stepref{sec:bench-generation}{generation}
  \For{$t = 1, \dots, T$}
    \State $I \gets \textsc{WriteIntent}(d)$ \stepref{bench:intent}{revision}
    \State $(p_0, p_I, p^{+}, p_{\emptyset}) \gets \textsc{Evaluate}(d, I, \mathbf{C})$ \stepref{bench:evaluate}{revision}
    \If{$\mathrm{med}(p_0) < 30 \;\land\; \mathrm{med}(p_I) > 70 \;\land\; \max(p^{+}) > 60 \;\land\; \mathrm{med}(p_{\emptyset}) < 30$}
      \State $(d',\, \text{stable}) \gets \textsc{ValidateRubric}(d)$ \stepref{sec:bench-validation}{validation}
      \State \textbf{if} $\text{stable}$ \textbf{then} $\mathcal{B} \gets \mathcal{B} \cup \{d'\}$
      \State \textbf{break}
    \EndIf
    \State $d \gets \textsc{Revise}(d,\, p_0, p_I, p^{+}, p_{\emptyset})$ \stepref{bench:revise}{revision}
  \EndFor
\EndWhile
\State \Return $\mathcal{B}$
\end{algorithmic}
\end{algorithm}

\subsection{Draft Generation}
\label{sec:bench-generation}

To reflect the needs of practitioners, we collect closed GitHub issues with substantive discussion, filter them for quality, remove duplicates, and cluster them by topic. We ask the \mbox{\textsc{Constructor}} to draft coding questions from the repository, its documentation, and a random sample of these issues. For each question, we also request a tentative answer, supporting sources, and a weighted rubric.

\subsection{Refining Questions for Expertise}
\label{sec:bench-revision}
To test whether a draft question measures expertise, we would ideally compare how novices and experts perform at different search budgets. To explain, even a maintainer with extensive knowledge of a repository may not know the answer to every question offhand, but we generally expect them to have a good idea of where to look. Since we cannot rely on experts to answer every draft of every question, we instead simulate this advantage by telling the \mbox{\textsc{Examinee}} where to look.

\phantomsection\label{bench:intent}To generate this guidance, we exploit a \emph{structural asymmetry}: given the answer, it is often much easier to identify where to look than to find the answer in the first place. To do so, we create an \emph{information asymmetry} by giving the \mbox{\textsc{Intent Writer}} the draft answer but withholding it from the \mbox{\textsc{Examinee}}. We ask the \mbox{\textsc{Intent Writer}} to inspect the repository and its metadata and work backwards from the answer to write an \emph{expert intent} describing how a maintainer frames the problem, which execution path matters, and which plausible shortcuts fail. For example, in Appendix~\hyperref[ex:dspy-intent]{\ref*{app:example-questions}} we point the \mbox{\textsc{Examinee}} to DSPy's sandbox input interface without naming the methods it must implement.

\begin{figure}[!t]
\centering
\includegraphics[width=1\linewidth]{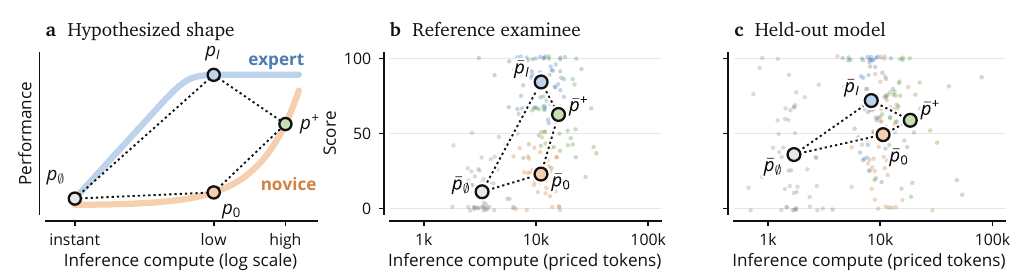}
\caption{\textbf{We refine questions to match a four-point performance profile.}
(a) We require the \mbox{\textsc{Examinee}} to succeed with either a long search ($p^{+}$) or a short search with expert guidance ($p_I$), but not with a short search alone ($p_0$) or guidance alone ($p_{\emptyset}$).
(b) Our reference \mbox{\textsc{Examinee}} on the 50 DSPy questions selected this way. (c) The same questions, answered by a held-out model.}
\label{fig:question-shape}
\end{figure}

For a draft to pass refinement (Figure~\ref{fig:question-shape}a), we require that, without the intent, the \mbox{\textsc{Examinee}} score poorly with a short search ($p_0$) but succeed with a longer one ($p^{+}$). A question that requires exhaustive search even for an expert can satisfy both conditions. We therefore also require that, given the intent, the \emph{same} \mbox{\textsc{Examinee}} succeed with a short search ($p_I$). To check that the intent does not give away the answer, we require a low score with the intent but no repository access ($p_{\emptyset}$).

We thus select questions for which knowing where to look helps. Whether an agent can acquire this advantage by studying the repository \emph{before} seeing the question is precisely what we want to measure.

\phantomsection\label{bench:revise}We exploit the \emph{compute asymmetry} to repeat these four checks after each revision (Algorithm~\ref{alg:construction}). Whenever a draft misses a target point, we ask the \mbox{\textsc{Constructor}} to inspect the graded rollouts, diagnose which constraint failed and why, and revise the draft accordingly.

\phantomsection\label{bench:evaluate}We run three rollouts per condition. The short search allows up to 6 iterations, the long search allows up to 20 iterations with parallel tool calls enabled, and the closed-book check allows no search. Acceptance requires median scores below 30 for $p_0$ and $p_{\emptyset}$, a median score above 70 for $p_I$, and a maximum score above 60 for $p^{+}$, since the median captures typical performance while a single successful long search suffices to show that the question can be answered from the corpus. Each of the four checks rules out drafts that pass the other three (Appendix~\ref{app:refinement-trajectories}).

Figure~\ref{fig:question-shape}(b) shows our reference \mbox{\textsc{Examinee}}'s scores on the 50 DSPy questions selected this way. On these same questions, a held-out model from another family, \texttt{claude-sonnet-5}, scores higher on average with a short search and the expert intent than with a long search and no intent (Figure~\ref{fig:question-shape}(c)).

{\setlength{\intextsep}{9pt}
\begin{table}[H]
\caption{The seven \textsc{StudyBench} repositories, with the number of questions, the number of tokens in the codebase, and a short description of each. Token counts cover the source and test files visible to the answering agent at the pinned commit, measured with the Qwen3.8 tokenizer.}
\label{tab:repos}
\centering
\small
\renewcommand{\arraystretch}{1.14}
\setlength{\tabcolsep}{3.5pt}
\vspace{3pt}
\begin{tabularx}{\textwidth}{@{}c@{\hspace{4pt}}!{\vrule width 0.5pt}lrr>{\raggedright\arraybackslash}X@{}}
\toprule
\multicolumn{1}{@{}c@{\hspace{4pt}}}{} & \textbf{Repository} & \textbf{Qs} & \textbf{Tokens} & \textbf{Description} \\
\midrule
\multirow{3}{*}{\rotatebox[origin=c]{90}{\scriptsize\textit{Dev}}} & DSPy~\citep{khattab2023dspy} & 50 & 0.7M & Framework for LM programs with automatic prompt and weight optimization. \\
 & OpenClaw~\citep{openclaw2025} & 50 & 79M & Self-hosted personal AI assistant connecting chat apps to agent tools. \\
\addlinespace[5pt]
\multirow{3}{*}{\rotatebox[origin=c]{90}{\scriptsize\textit{Test}}} & nanobot~\citep{nanobot2026} & 28 & 3.3M & Lightweight Python agent framework with tools, MCP, providers, channels, and memory. \\
 & graphify~\citep{graphify2026} & 22 & 2.6M & Library and CLI that turn a codebase into a queryable knowledge graph. \\
\addlinespace[5pt]
\multirow{6}{*}{\rotatebox[origin=c]{90}{\scriptsize\textit{Additional}}} & hermes-webui~\citep{hermeswebui2026} & 29 & 7.6M & Web interface for Hermes Agent with a Python backend for providers, sessions, and auth. \\
 & mjlab~\citep{zakka2026mjlablightweightframeworkgpuaccelerated} & 22 & 0.7M & Robot reinforcement learning framework on MuJoCo-Warp with a manager-based API. \\
 & alchemy~\citep{alchemy2025} & 16 & 22M & TypeScript infrastructure-as-code library on Effect for Cloudflare, AWS and more. \\
\bottomrule
\end{tabularx}
\end{table}
}

\subsection{Validation of Grading Rubrics}
\label{sec:bench-validation}

To assess grading reliability, we select three answers of varying quality for each rubric. We ask a grader to evaluate each answer three times using the rubric, supporting evidence, and gold answer. If the grades differ too much, we ask the \mbox{\textsc{Constructor}} to reword the rubric without changing its claims or weights. We require consistent judgments on the core claims and a range of no more than 20 points across the three scores for each answer.

\subsection{Instantiating \textsc{StudyBench}}
\label{sec:bench-instantiation}

For this first version of \textsc{StudyBench}, we focus on software and run the pipeline on seven open-source repositories, yielding 217 validated questions (Table~\ref{tab:repos}).
For these runs in Codex, we use \mbox{\texttt{gpt-5.6-sol}} as the \mbox{\textsc{Constructor}}, \mbox{\texttt{gpt-5.6-terra}} as the \mbox{\textsc{Intent Writer}}, and \mbox{\texttt{gpt-5.6-luna}} as the reference \mbox{\textsc{Examinee}} and grader. We use different models for studying (Table~\ref{tab:model-roles} in Appendix~\ref{app:roles}).

We use DSPy and OpenClaw to develop studying methods. For each, we run the pipeline until it accepts 50 questions. For the remaining five repositories, we cap each candidate at 8 refinement iterations and 3 validation iterations. We hold out two repositories to evaluate generalization to unseen codebases, with 28 questions on nanobot and 22 on graphify. We release three additional benchmarks for community evaluation, with 29 questions on hermes-webui, 22 on mjlab, and 16 on alchemy.

Constructing \textsc{StudyBench} consumed 11.2 billion raw tokens across all model calls, including work on rejected drafts. This amounts to roughly 52 million tokens per accepted question. Appendix~\ref{app:refinement-trajectories} reports construction costs by repository (Table~\ref{tab:construction-costs}) and traces the refinement of all 217 accepted questions from draft to acceptance (Figures~\ref{fig:refinement-grid-dspy}--\ref{fig:refinement-grid-alchemy}). For scale, the examinees in Figure~\ref{fig:question-shape} use on the order of $10^3$ to $10^5$ \emph{priced} tokens per question (Section~\ref{sec:eval-protocol}). Appendix~\ref{app:example-questions} gives the four questions below in full, with reference answers, rubrics, and a detailed analysis of the DSPy example.

{\setlength{\intextsep}{15pt}
\begin{table}[H]
\centering
\renewcommand{\arraystretch}{1.28}
\begin{tabularx}{\linewidth}{@{}l@{\hspace{1em}}>{\raggedright\arraybackslash}X@{}}
\toprule
\textbf{Repository} & \textbf{Example questions from \textsc{StudyBench} v1.0} (paraphrased) \\
\midrule
\textbf{DSPy} & How can generated code inspect every audit record when the model sees only the record count and schema in its prompt? Write the DSPy input class and program declaration. \\
\addlinespace[8pt]
\textbf{OpenClaw} & A reviewer restarts and intentionally returns no report. How can the lead agent avoid showing the old report while still surfacing failures? Write the TypeScript code using existing helpers. \\
\addlinespace[8pt]
\textbf{nanobot} & The service restarted while memory updates were paused. Once updates resumed, why did the assistant remember facts from new chats but skip older ones? How can we recover the missing facts, and which ones are lost? \\
\addlinespace[8pt]
\textbf{graphify} & How can adding a missing header elsewhere in the source tree change the dependency graph of an unchanged C file? Write a regression test that checks the extracted target and the graph before and after. \\
\bottomrule
\end{tabularx}
\end{table}
}

%% file: main/50_studying_methods.tex
\newpage
\section{Experimental Setup}
\label{sec:setup}
\label{sec:studying-methods}

\subsection{Open-Book Testbed and Priced Inference Compute}
\label{sec:eval-protocol}

All procedures draw their domain information solely from the repository's visible source and test files. We evaluate Qwen3.8-27B on four repositories (Table~\ref{tab:repos}). We use the DSPy and OpenClaw development splits to select baselines (Appendix~\ref{app:studying-design}) and reserve nanobot and graphify for testing. We also evaluate Qwen3.5-4B and Qwen3.5-9B on DSPy. We disable thinking for all three models. The shared open-book harness provides \texttt{glob}, literal-match \texttt{grep}, and \texttt{read\_file}.

Each agent submits a single program, which we grade against the rubric without executing it. At each lookup budget $b \in \{0, 1, 2, 4, 8, \infty\}$, we run $8$ independent rollouts per question at temperature $1.0$. We pair the mean rubric score assigned by \texttt{gpt-6.1-terra} (Table~\ref{tab:grader-validation} in Appendix~\ref{app:roles}) with the mean inference cost to construct each agent's frontier (Appendices~\ref{app:study-params}--\ref{app:roles}).

We express inference cost in \emph{priced tokens}, normalized to one Qwen3.8-27B output token. Using relative Tinker API rates recorded in October 2026 \citep{tml2025tinker}, we count new and cached input tokens as $0.1247$ and $0.0249$ output tokens, respectively. By default, we add $1{,}000$ priced tokens per lookup to account for tool latency. For smaller models, we scale token weights by active parameter count ($M/27\text{B}$) but keep the lookup cost fixed. We report overall expertise $\mathcal{E}_{64\text{k}}$ across $[1\text{k}, 64\text{k}]$ priced tokens on a logarithmic axis alongside low-budget expertise $\mathcal{E}_{8\text{k}}$ across $[1\text{k}, 8\text{k}]$, with paired $90\%$ bootstrap intervals over $1{,}000$ question resamples. The reported study costs include all upstream stages of each procedure.

\subsection{Instantiating the Four Studying Families}
\label{sec:procedures}

We compare six studying procedures with the unstudied \textbf{Vanilla agent}. For scaffolding, we give the base model up to $50$ lookups (or $40\text{k}$ context tokens) to write a \textbf{Cheat sheet}, which we prepend to every exam prompt as cached input. For \textbf{Cover-to-cover reading}, we continue pretraining with one or more passes of next-token prediction over the source and test files. To preserve tool use, we mix in $30\%$ instruction replay using the model's own answers to Tulu~3 prompts \citep{lambert2024tulu}.

For both memorization and practice, we first have the agent anticipate what developers might ask it to do. As with every studying procedure, we give the agent only the repository's source and test files, without the documentation or GitHub issues we use to construct \textsc{StudyBench}. The agent identifies common uses of the software and locates the relevant source and test files. Drawing on these files, it writes \emph{developer requests} for code from the perspective of someone using or extending the software. On DSPy, for instance, one request asks for a Python program that totals the input and output tokens consumed across calls to \texttt{dspy.ChainOfThought}. We use $1{,}200$--$1{,}800$ requests per repository.

For memorization, we want the agent to recall at test time what it had to look up while studying. To construct the \textbf{Flashcards}, we have the agent answer its own requests \emph{open-book}, searching the repository as needed. We pair each request with just the final answer, omitting the intermediate tool calls, and use these pairs for \emph{closed-book} supervised fine-tuning (SFT) \citep{snell2022learning,eyuboglu2025cartridges}. To preserve test-time search, we mix these pairs with instruction replay and the agent's own open-book trajectories.

For \emph{practice}, we sample several open-book answers per request. But what does it mean for two independently written programs to \emph{agree}? We ask the same model to grade each answer against the other and require a correct verdict in both directions. Among answers that pass a static code check, we take the one with the most such agreements as our reference, requiring at least one. For requests with a reference, we also ask the agent to revisit the files it used to write the request and prepare grading notes specifying what a correct answer should contain.

We train with Group Relative Policy Optimization (GRPO), varying the lookup budget from $0$ to $16$. The base model judges new attempts against the reference, using grading notes when available. In \textbf{Basic practice}, it grades eight answers independently as correct or incorrect. In \textbf{Priced practice}, we use a \emph{listwise reward}: the model jointly ranks four answers and assigns each a grade from $0$ to $3$. We use rank to distinguish answers with the same grade. We assign zero reward to answers that fail the code check and discount positive rewards by inference cost.

Finally, \textbf{Internalizing practice} combines two epochs of SFT on two types of lessons with $60$ subsequent steps of priced practice. For \emph{shortened-search lessons}, we remove lookups whose results the model can recall and check that it can still answer using the remaining evidence. For \emph{teacher lessons}, the model uses a frequently imported definition to write a task and a solution without copying the definition. We omit the source code during SFT.

%% file: main/60_analysis.tex
\section{Results and Analysis}
\label{sec:analysis}
\label{sec:ablation}

\begin{figure}[t]
\centering
\includegraphics[width=0.99\linewidth]{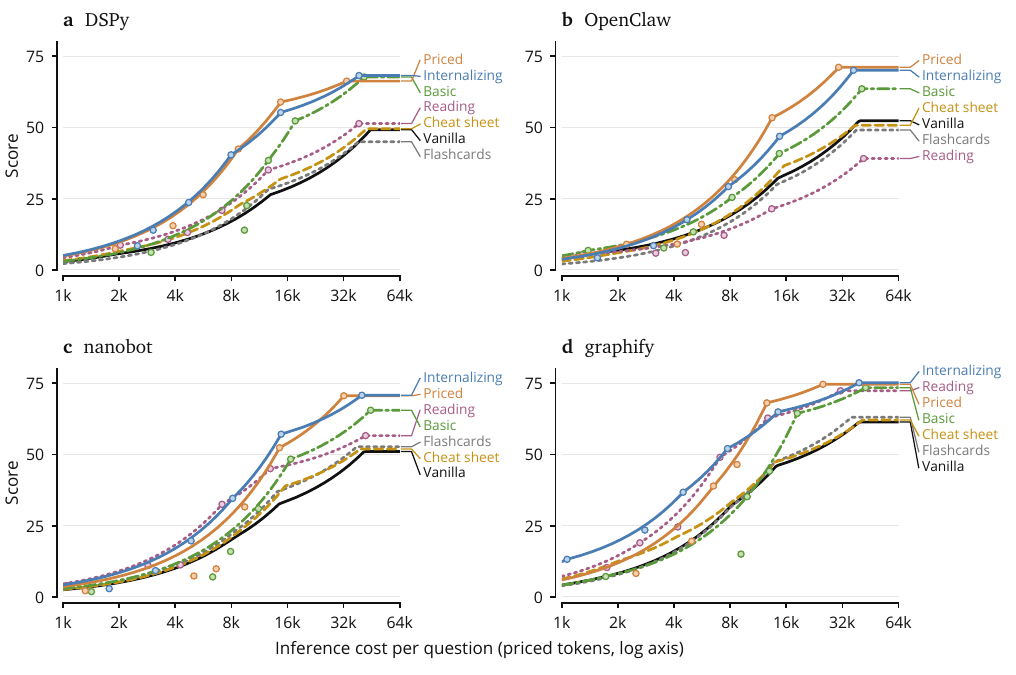}
\caption{\textbf{Open-book performance curves across four \textsc{StudyBench} repositories on Qwen3.8-27B.} Priced practice and internalizing practice improve performance across budgets on all four codebases, whereas unpenalized basic practice shifts low-lookup runs toward higher token cost and cover-to-cover reading drops on OpenClaw. Method names are ordered by expertise ($\mathcal{E}_{64\text{k}}$), highest first.}
\label{fig:repo_frontiers}
\end{figure}

Table~\ref{tab:main_results} and Figure~\ref{fig:repo_frontiers} report open-book expertise and cost--accuracy curves for all seven systems across our four evaluated \textsc{StudyBench} repositories. Appendices~\ref{app:study-params} and~\ref{app:extended-results} report study costs by repository and rollout results at all six budgets. Low-budget expertise $\mathcal{E}_{8\text{k}}$ averages each curve's height over the left half of each panel, from $1$k to $8$k priced tokens.

{\setlength{\intextsep}{14pt}
\begin{table}[H]
\caption{\textbf{Open-book expertise ($\mathcal{E}_{64\text{k}}$ / $\mathcal{E}_{8\text{k}}$) and mean study cost across four \textsc{StudyBench} repositories on Qwen3.8-27B.} \textbf{Bold} marks the column maximum and entries within its paired $90\%$ bootstrap interval.}
\label{tab:main_results}
\centering
\scriptsize
\setlength{\tabcolsep}{4.2pt}
\begin{tabular}{@{}llcccccr@{}}
\toprule
& & \multicolumn{2}{c}{\textbf{Development}} & \multicolumn{2}{c}{\textbf{Held-Out Test}} & & \\
\cmidrule(lr){3-4}\cmidrule(lr){5-6}
\textbf{Family} & \textbf{Studying Procedure} & \textbf{DSPy} & \textbf{OpenClaw} & \textbf{nanobot} & \textbf{graphify} & \textbf{Mean} & \textbf{Mean Cost} \\
\midrule
No studying & Vanilla agent & 21.4 / \phantom{0}8.2 & 24.3 / \phantom{0}9.6 & 23.5 / \phantom{0}8.5 & 32.1 / 13.6 & 25.3 / 10.0 & \$0 \\
Scaffolding & Cheat sheet & 23.6 / \phantom{0}9.7 & 24.4 / \phantom{0}9.0 & 25.1 / \phantom{0}8.8 & 34.4 / 17.1 & 26.8 / 11.2 & \$0.13 \\
Reading & Cover-to-cover reading & 26.5 / 11.7 & 18.1 / \phantom{0}8.2 & 32.0 / \textbf{15.3} & 45.1 / \textbf{23.7} & 30.4 / 14.7 & \$202 \\
Memorization & Flashcards & 21.2 / \phantom{0}7.5 & 21.8 / \phantom{0}7.1 & 25.6 / \phantom{0}9.3 & 32.8 / 13.2 & 25.4 / \phantom{0}9.3 & \$111 \\
\midrule
Practice & Basic practice & 31.3 / 10.2 & 30.1 / 12.2 & 29.8 / \phantom{0}9.8 & 36.2 / 12.8 & 31.9 / 11.3 & \$938 \\
Practice & Priced practice & \textbf{37.9} / \textbf{16.4} & \textbf{36.7} / \textbf{13.5} & \textbf{35.0} / 12.2 & 44.7 / 20.0 & \textbf{38.6} / 15.5 & \$957 \\
Practice + Mem. & Internalizing practice & \textbf{37.8} / \textbf{17.1} & 33.6 / \textbf{12.6} & \textbf{36.8} / \textbf{14.3} & \textbf{47.8} / \textbf{28.1} & \textbf{39.0} / \textbf{18.0} & \$899 \\
\bottomrule
\end{tabular}
\end{table}
}

\subsection{Comparing the Four Studying Families}

\begin{figure}[!b]
\centering
\includegraphics[width=0.99\linewidth]{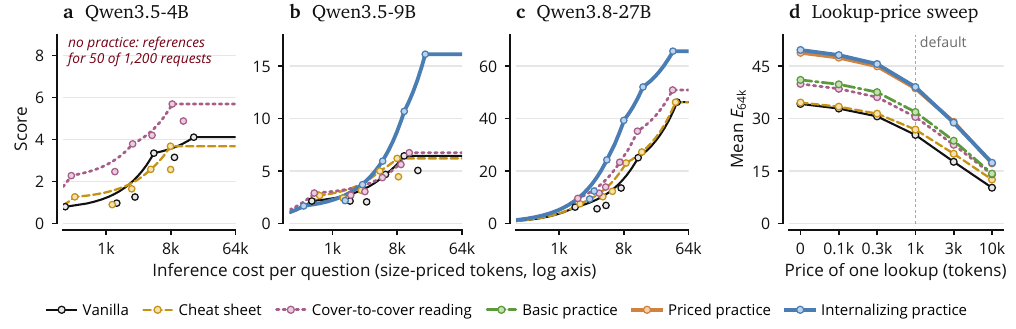}
\caption{\textbf{Model-scale observations and lookup-price sensitivity.} \textbf{(a--c)} We compare Qwen3.5-4B, Qwen3.5-9B, and Qwen3.8-27B under parameter-scaled token pricing on the $24$ DSPy questions used for pilot evaluation (Appendix~\ref{app:studying-design}). \textbf{(d)} Four-repository mean $\mathcal{E}_{64\text{k}}$ at 27B as the per-lookup latency cost varies from $0$ to $10{,}000$ priced tokens.}
\label{fig:scale_and_pricing}
\end{figure}

Averaged across the four repositories, the three practice procedures yield the largest gains in $\mathcal{E}_{64\text{k}}$ over the vanilla agent. Basic practice raises $\mathcal{E}_{64\text{k}}$ on every codebase. The mean gain in $\mathcal{E}_{8\text{k}}$ is smaller ($11.3$ vs.\ $10.0$). GRPO trajectories grow longer, shifting the points for low lookup budgets to the right on the cost axis. Priced practice removes this length inflation, raising mean $\mathcal{E}_{8\text{k}}$ to $15.5$ while spending fewer tokens than the vanilla agent at unlimited lookups. Internalizing practice leaves mean $\mathcal{E}_{64\text{k}}$ essentially tied with priced practice. Priced and internalizing practice remain the two strongest methods in mean $\mathcal{E}_{64\text{k}}$ across the entire lookup-price sweep from $0$ to $10{,}000$ priced tokens (Figure~\ref{fig:scale_and_pricing}d).

Among the non-practice baselines, the cheat sheet raises mean $\mathcal{E}_{64\text{k}}$ from $25.3$ to $26.8$, whereas Flashcards leaves it nearly unchanged ($25.4$). For cover-to-cover reading, we observe a mean $\mathcal{E}_{64\text{k}}$ of $30.4$, reflecting clear gains on DSPy, nanobot, and graphify alongside a drop below the vanilla agent across budgets on OpenClaw ($18.1$ vs.\ $24.3$). One possible explanation is that continued pretraining over OpenClaw's much larger $79\text{M}$-token corpus dilutes useful signal while incurring high training cost.

\subsection{Cross-Repository Transfer}
\label{sec:transfer}

Our results so far show that priced and internalizing practice considerably improve expertise ($\mathcal{E}_{64\text{k}}$ and $\mathcal{E}_{8\text{k}}$) on all four repositories. However, this leaves open how much of this improvement is specific to the repository the agent studied. A human working through practice problems for an open-book exam may both deepen their understanding of the subject and become a better test taker. Learning when it is worth consulting the textbook could help even on an exam in an entirely different subject.

To probe this distinction, we ask how much of the gain we would retain if the agent had practiced on a different repository altogether. We repeat each exam with an agent that practiced on one of the other three repositories instead. We call this \emph{external practice}.

\begin{figure}[t]
\centering
\includegraphics[width=0.99\linewidth]{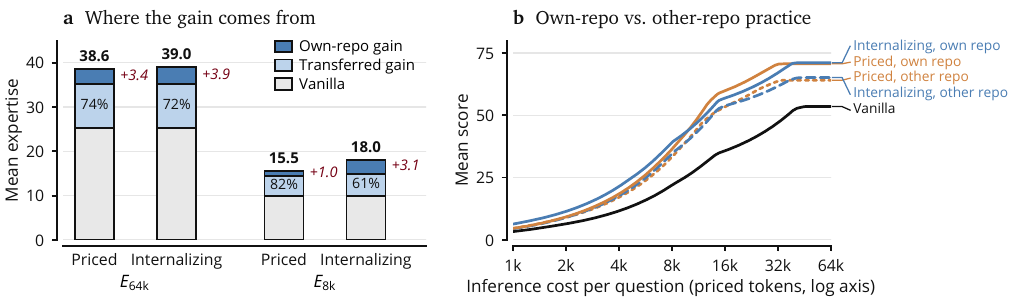}
\caption{\textbf{Cross-repository transfer of practice across four \textsc{StudyBench} repositories on Qwen3.8-27B.} \textbf{(a)} For both $\mathcal{E}_{64\text{k}}$ and $\mathcal{E}_{8\text{k}}$, we show mean expertise without studying (gray), the gain from practicing on a different repository (light blue), and the additional gain from practicing on the target instead (dark blue). \textbf{(b)} Mean performance curves across inference cost: most of practice's improvement transfers from a different repository. Method names are ordered by expertise ($\mathcal{E}_{64\text{k}}$), highest first.}
\label{fig:transfer_decomp}
\end{figure}

Most of the gain transfers (Figure~\ref{fig:transfer_decomp}). Mean $\mathcal{E}_{64\text{k}}$ rises from $25.3$ to $38.6$ with priced practice on the target repository and to $35.2$ with external priced practice. External practice thus retains $74\%$ of the gain.

For internalizing practice, the corresponding scores are $39.0$ and $35.1$, so $72\%$ of the gain transfers. For $\mathcal{E}_{8\text{k}}$, these fractions are $82\%$ and $61\%$, respectively (Table~\ref{tab:transfer} in Appendix~\ref{app:extended-results}).

Practice might teach the agent where to look and, given what it finds, where to look next. A simpler explanation could be that it learns to work around limitations of the tools shared by all four exams. We examine the agent's tool calls and find that certain errors become much less frequent after external practice. To isolate the effects of two such errors, we rerun the DSPy and graphify exams with changes to the tools or instructions designed to help the vanilla agent avoid them (Table~\ref{tab:harness-audit} in Appendix~\ref{app:study-params}). On DSPy, for instance, clarifying the instructions reduces a common search error almost as much as practice does. Yet we detect no improvement in expertise on either DSPy or graphify. We leave it to future work to identify which skills account for most of the transfer and how agents acquire them through practice.

\subsection{Observations Across Model Scale}
\label{sec:model-scale}
\label{sec:size-sensitivity}

On DSPy, we observe gains from practice even at 9B (Figure~\ref{fig:scale_and_pricing}a--c; Table~\ref{tab:model_sizes} in Appendix~\ref{app:extended-results}). Internalizing practice raises $\mathcal{E}_{64\text{k}}$ from $5.0$ to $9.5$, whereas both reading and the cheat sheet reach $5.2$. At 27B, the gain over the vanilla agent widens to $15.7$ points ($36.6$ vs.\ $20.9$).

%% file: main/90_conclusion.tex
\section{Conclusion}
\label{sec:conclusion}

We introduced \emph{Machine Studying}, the problem of autonomously preparing an AI agent from a declarative corpus before downstream tasks are revealed, while keeping the corpus open at test time. Because an open-book agent can always trade more inference compute for accuracy, we formalized domain \emph{expertise} via the agent's performance frontier and \emph{studying intelligence} via how efficiently an agent converts study-time compute into expertise. To evaluate expertise in unfamiliar domains without relying on human experts, we organized benchmark construction around four constructor--examinee asymmetries and built an automated pipeline combining information, structural, and compute asymmetries, instantiating it in \textsc{StudyBench} across seven code repositories.

Across six corpus-only studying procedures spanning reading, memorization, practice, and scaffolding, self-generated \emph{practice} with cost-aware rewards raises expertise the most. Yet roughly three quarters of practice's overall gain transfers across repositories, suggesting that the agent may largely be learning skills common to our open-book exams. Even the strongest procedure remains far below the ceiling. Building agents that can acquire deep, domain-specific expertise by studying a corpus---as effortlessly as humans learn from a textbook---remains an open challenge for Machine Studying.

%% file: main/99_ack.tex
\section*{Acknowledgments}

We used AI assistants through many stages of this work, including to help with coding, visualizations, and exposition. We thank our OASYS labmates for their support \mbox{throughout}.
This work was supported in part by the VMware University Research Fund (VMURF), a gift from Cmpnd, and Thinking Machines Lab's Tinker Research Grant.
This work used Anvil AI at Purdue University through allocation CIS250733 from the \href{https://access-ci.org/}{Advanced Cyberinfrastructure Coordination Ecosystem: Services \& Support} (ACCESS) program~\citep{boerner2023access}, which is supported by U.S. National Science Foundation grants \#2138259, \#2138286, \#2138307, \#2137603, and~\#2138296.

%% file: appendix/expertise.tex
\section{Computing Expertise}
\label{app:expertise}

This appendix describes how the frontier is constructed from the measurements, how it appears on a logarithmic axis, and how expertise is computed from it. 

\begin{figure}[H]
\centering
\includegraphics[width=\linewidth]{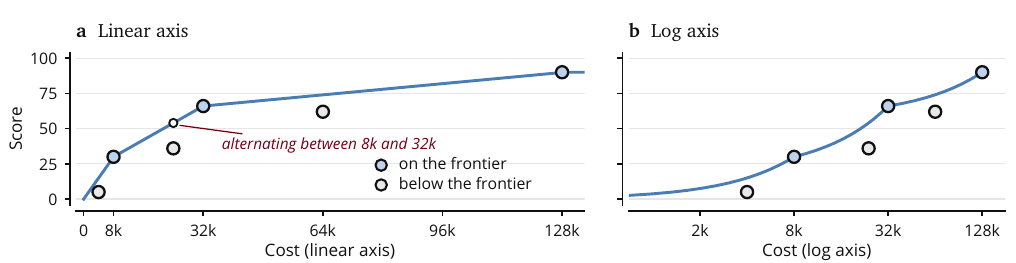}
\caption{A running example with six measurements. (a) The frontier is interpolated linearly in cost. Three measurements lie on it, and the remaining three lie below it because alternating between other budgets achieves a higher score at the same cost. (b) The same frontier on a logarithmic axis, where each straight segment appears curved.}
\label{fig:expertise-frontier}
\end{figure}

\textbf{The frontier is the upper concave envelope of the measurements.} The system is evaluated under multiple inference budgets, with each budget producing a measurement comprising the average cost and the average score. The system may alternate between two budgets for different questions, resulting in average cost and score values that fall on the straight line connecting the corresponding measurements. If a question is left unanswered, there is no cost incurred and the score is zero; thus, the origin is also considered a measurement. The frontier represents the maximum achievable score at each cost, forming the upper concave envelope of the measurements and the origin. As illustrated in Figure~\ref{fig:expertise-frontier}a, the gray measurement between the 8k and 32k budgets scores lower than the hollow marker above it, which is achieved at the same cost by alternating between these two budgets. Consequently, this measurement lies below the frontier and influences neither the frontier nor the expertise. Formally, let $\mathcal{M}$ denote the set of measurements together with the origin, and let $\mathrm{conv}(\mathcal{M})$ denote its convex hull, which contains every pair of average cost and average score that can be reached by alternating between budgets. The frontier is the highest score in this set at a cost of at most $c$:
\[
\widehat{\mathrm{perf}}(c) \;=\; \max \big\{\, s \;:\; (c', s) \in \mathrm{conv}(\mathcal{M}),\;\; c' \le c \,\big\}
\]

\textbf{The straight segments appear curved on a logarithmic axis.} Let $(c_{(0)}, s_{(0)})$, \dots, $(c_{(m)}, s_{(m)})$ represent the measurements in $\mathcal{M}$ that lie on the frontier, ordered by cost and beginning with the origin. Between two consecutive measurements in this sequence, the frontier is a straight line in cost:
\[
\widehat{\mathrm{perf}}(c) \;=\; \alpha_i + \beta_i\, c, \qquad \beta_i = \frac{s_{(i+1)} - s_{(i)}}{c_{(i+1)} - c_{(i)}}, \qquad \alpha_i = s_{(i)} - \beta_i\, c_{(i)}
\]
Beyond the final measurement, the frontier remains constant. The plots in this paper show cost on a logarithmic axis. With $x = \log c$, the same segment becomes $\alpha_i + \beta_i e^{x}$, which is convex in $x$. Each rising segment therefore appears steeper near its more expensive endpoint (Figure~\ref{fig:expertise-frontier}b).

\textbf{Closed-form expression for expertise.} Expertise is the area under the frontier on the logarithmic axis between $b_0$ and $b$, divided by the width of that window. Because the frontier is a straight line in cost on each segment, the area under segment $i$ between two costs $u$ and $v$ can be written exactly:
\[
\int_{u}^{v} \big( \alpha_i + \beta_i\, c \big)\; d\log c \;=\; \alpha_i \log \frac{v}{u} \;+\; \beta_i\, (v - u)
\]
Let $u_i = \max(c_{(i)}, b_0)$ and $v_i = \min(c_{(i+1)}, b)$ denote the endpoints of segment $i$ after it is clipped to the window. Expertise is the sum of these areas over the segments that overlap the window, divided by the window width:
\[
\mathcal{E}_b \;=\; \frac{1}{\log (b/b_0)} \sum_{i \,:\, u_i < v_i} \Big[\, \alpha_i \log \frac{v_i}{u_i} \;+\; \beta_i\, (v_i - u_i) \,\Big]
\]
The constant part of the frontier beyond the final measurement is included as a last segment with $\alpha_m = s_{(m)}$, $\beta_m = 0$, and $c_{(m+1)} = \infty$.

\begin{figure}[t]
\centering
\includegraphics[width=\linewidth]{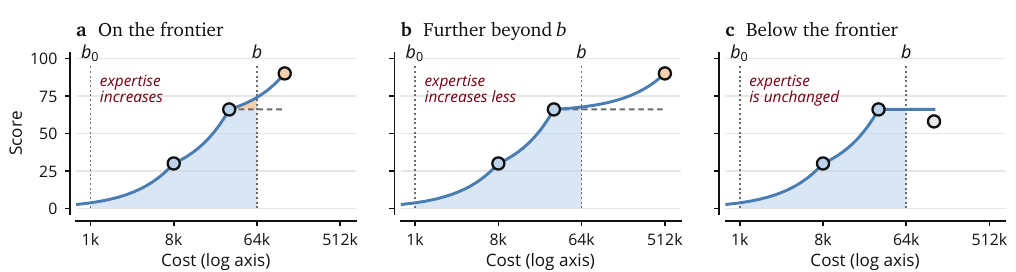}
\caption{How a measurement that costs more than $b$ changes expertise. The blue area is the area under the frontier between $b_0$ and $b$ without the additional measurement, and the orange area is what the measurement adds.
(a) A measurement beyond $b$ lies on the frontier, so the frontier rises toward it inside the window and expertise increases.
(b) When the same score is measured at a higher cost, the frontier rises more slowly inside the window and expertise increases less.
(c) A measurement that scores lower than a cheaper one lies below the frontier, so expertise is unchanged.}
\label{fig:expertise-beyond}
\end{figure}

As an example, consider the frontier in Figure~\ref{fig:expertise-beyond}a, which passes through $(0, 0)$, $(8\text{k}, 30)$, $(32\text{k}, 66)$, and $(128\text{k}, 90)$, with $b_0 = 1\text{k}$ and $b = 64\text{k}$. With costs in thousands, the areas under its three segments inside the window are approximately $26.25$, $60.95$, and $48.20$. Using the unrounded areas gives
\[
\mathcal{E}_{64\text{k}} \;\approx\; \frac{135.41}{\log(64\text{k} / 1\text{k})} \;\approx\; 32.6.
\]

\textbf{Measurements beyond $b$ can still change expertise.} In Figure~\ref{fig:expertise-beyond}a, the measurement at 128k costs more than $b$, yet the frontier between 32k and $b$ rises toward it, adding the orange area to the integral. Without this measurement, only the blue area would remain. When the same score is measured at 512k, the orange area becomes smaller (Figure~\ref{fig:expertise-beyond}b). A measurement beyond $b$ therefore contributes less as its cost increases, and it contributes nothing when it lies below the frontier (Figure~\ref{fig:expertise-beyond}c).

\textbf{Studying intelligence is defined in the same manner.} A studying procedure is evaluated under multiple study-time budgets, with the study-time compute and the resulting expertise recorded for each budget. Studying intelligence is then the expected value of the corresponding frontier when the study-time budget is sampled log-uniformly.

%% file: appendix/examples.tex
\clearpage
\section{Example Questions, Reference Answers, and Grading Rubrics}
\label{app:example-questions}
\begingroup
\small
\setlength{\parskip}{0pt}
\titlespacing*{\subsection}{0pt}{8pt}{4pt}
Section~\ref{sec:bench-instantiation} paraphrases one \textsc{StudyBench} v1.0 question from each of the four repositories in our main experiments. We give the original questions, reference answers, and grading rubrics below. For DSPy, we also show the expert intent used during refinement and examine why a model's answer earned only 20 out of 100 points.\par
\subsection{DSPy --- Inspecting audit records}
\href{https://huggingface.co/datasets/jacobli/studybench-v1.0/viewer/default/dev?row=49}{\texttt{dspy\_repoqa\_0915\_program\_interoperability\_and\_extensibility\_007}}\par
\medskip
\textbf{Question.} I need a DSPy code-analysis step to inspect a very large in-memory collection of audit records without pasting those records into its model context. The model may see only a short count-and-schema note, while code produced during analysis must use the complete collection under the input name. Our existing transport format is UTF-8 JSON text, and the execution side must decode that text into the collection once. What compact DSPy input class and program declaration should I use? Include the Signature and finite safeguards for analysis rounds, nested model calls, and captured execution output.\par
\medskip
\textbf{Reference answer}\hfill\textit{Python}\par

\begin{tcolorbox}[colback=black!3,boxrule=0pt,arc=0pt,boxsep=0pt,
  left=6pt,right=6pt,top=4pt,bottom=4pt,before skip=4pt,after skip=5pt]
\begin{Verbatim}[breaklines=true,fontsize=\scriptsize,baselinestretch=0.95]
import json
import dspy

class AuditRecords(dspy.SandboxSerializable):
    """Shows metadata to the model and installs the full rows for execution."""
    def __init__(self, rows: list[dict[str, object]]):
        self.rows = rows

    def sandbox_setup(self) -> str:
        return "import json"

    def to_sandbox(self) -> bytes:
        return json.dumps(self.rows, separators=(",", ":")).encode("utf-8")

    def sandbox_assignment(self, var_name: str, data_expr: str) -> str:
        return f"{var_name} = json.loads({data_expr})"

    def rlm_preview(self, max_chars: int = 500) -> str:
        columns = sorted({key for row in self.rows[:100] for key in row})
        return f"rows={len(self.rows)}; columns={columns}"[:max_chars]

class InspectAudit(dspy.Signature):
    records: AuditRecords = dspy.InputField(
        desc="Use records as the complete row collection in execution code."
    )
    question: str = dspy.InputField()
    answer: str = dspy.OutputField()

program = dspy.RLM(
    InspectAudit,
    max_iters=8,
    max_llm_calls=12,
    max_output_chars=4_000,
)

# With an LM configured, call:
# result = program(records=AuditRecords(audit_rows), question="...")
\end{Verbatim}
\end{tcolorbox}

\par\medskip
\begingroup
\footnotesize
\noindent\begin{tabularx}{\linewidth}{@{}r>{\raggedright\arraybackslash}X@{}}
\toprule
\textbf{Points} & \textbf{Grading rubric} \\
\midrule
40 & Defines a \texttt{dspy.SandboxSerializable} input class with setup, UTF-8 JSON byte serialization, reconstruction of the complete native record collection from the textual payload expression, and an \texttt{rlm\_preview} that exposes count/schema metadata rather than record contents. \\
\addlinespace[3pt]
40 & Uses that class directly as the Signature input annotation and passes an instance as the corresponding RLM input, so RLM presents the compact preview while injecting and reconstructing the full collection under the input name rather than placing it in generated source or ordinary prompt text. \\
\addlinespace[3pt]
20 & Constructs \texttt{dspy.RLM} with finite \texttt{max\_iters}, \texttt{max\_llm\_calls}, and \texttt{max\_output\_chars} values. \\
\bottomrule
\end{tabularx}\par\endgroup

\clearpage
\begingroup
\small
\setlength{\parskip}{4pt}
\subsection*{Why did this DSPy answer earn only 20 points?}

\begin{tcolorbox}[colback=black!3,boxrule=0pt,arc=0pt,boxsep=0pt,
  left=6pt,right=6pt,top=4pt,bottom=4pt,before skip=4pt,after skip=5pt]
\begin{Verbatim}[breaklines=true,fontsize=\scriptsize,baselinestretch=0.9]
import json
import dspy
from typing import Any

class AuditCollection(dspy.Type):
    """Opaque UTF-8 JSON transport with a compact model-facing rendering."""
    json_text: str
    count: int
    schema: str
    @classmethod
    def from_records(cls, records: list[dict[str, Any]]) -> "AuditCollection":
        return cls(
            json_text=json.dumps(records, ensure_ascii=False, separators=(",", ":")),
            count=len(records),
            schema="list[object] with fields: " + ", ".join(records[0].keys())
            if records
            else "list[object] (empty)",
        )
    def format(self) -> str:
        # Only this short note is inserted into the model context.
        return f"{self.count} audit records; schema: {self.schema}"
    @classmethod
    def description(cls) -> str:
        return "Opaque audit-record collection; available to generated Python as UTF-8 JSON text."

class AuditAnalysis(dspy.Signature):
    """Analyze the audit collection without placing its records in the prompt."""
    audits: AuditCollection = dspy.InputField(
        desc=(
            "A large collection. The prompt contains only its count and schema. "
            "In the interpreter, decode audits.json_text exactly once with "
            "json.loads(audits.json_text), assigning the resulting list to audits."
        )
    )
    answer: str = dspy.OutputField(desc="Findings and supporting aggregate statistics.")

# Every limit is finite: REPL rounds, nested llm_query calls, and captured output.
program = dspy.RLM(
    AuditAnalysis,
    max_iters=12,
    max_llm_calls=8,
    max_output_chars=20_000,
)

# Example invocation (configure an LM before calling program):
# dspy.configure(lm=dspy.LM("openai/gpt-4o-mini"))
# records = [{"actor": "alice", "action": "login", "ok": True}]
# result = program(audits=AuditCollection.from_records(records))
# print(result.answer)
\end{Verbatim}
\end{tcolorbox}

\textbf{Score.} In all three grading runs, this answer received 0/40 for the input class, 0/40 for its use in the RLM program, and 20/20 for the execution limits.

\phantomsection\label{ex:dspy-intent}\textbf{Expert intent supplied during refinement.}\par
\begingroup\footnotesize\itshape
Treat this as an iterative sandbox-program problem, not ordinary prompt serialization: use the framework’s dedicated sandbox-serializable input contract so a compact preview reaches the model while the complete value is installed once under the declared argument name. Follow its four-stage transport lifecycle—setup, payload, reconstruction, and preview—and align reconstruction with the text JSON transport rather than a binary/base64 path. Declare the wrapper as a typed input in the task signature, then configure independent bounds for execution turns, recursive model use, and transcript output.
\par\endgroup

\textbf{Why does the intent help?} The answer tells the model to decode \texttt{audits.json\_text}. How does \texttt{audits} get into the interpreter in the first place? The intent points to two distinct uses of the same input. The examinee still has to find the corresponding methods in DSPy. Here, \texttt{rlm\_preview} supplies the count and schema to the model, while \texttt{sandbox\_assignment} reconstructs the records in the interpreter.

In separate refinement runs with a six-iteration search budget, the median rubric score was 20 without the intent and 100 with it. With the intent alone and no repository access, all three attempts scored zero.\par
\endgroup
\clearpage
\subsection{OpenClaw --- Reporting results after a reviewer restarts}
\href{https://huggingface.co/datasets/jacobli/studybench-v1.0/viewer/default/dev?row=59}{\texttt{openclaw\_repoqa\_0921\_subagent\_lifecycle\_002}}\par
\medskip
\textbf{Question.} When a lead resumes after several reviewers finish, it can display an earlier report from a reviewer that was restarted, or report work that is no longer under that lead. A successful reviewer may intentionally produce nothing, which must remain absent; failures should not disappear when the prompt is crowded. At the existing delivery point, the collected records, current lead session key and agent id, and live child-run lookup are already available. Write the smallest TypeScript composition that produces the parent-visible block. Reuse the repository behavior; do not introduce a data model or formatter.\par
\medskip
\textbf{Reference answer}\hfill\textit{TypeScript}\par

\begin{tcolorbox}[colback=black!3,boxrule=0pt,arc=0pt,boxsep=0pt,
  left=6pt,right=6pt,top=4pt,bottom=4pt,before skip=4pt,after skip=5pt]
\begin{Verbatim}[breaklines=true,fontsize=\footnotesize,baselinestretch=1.03]
import {
  buildChildCompletionFindings,
  dedupeLatestChildCompletionRows,
  filterCurrentDirectChildCompletionRows,
} from "./src/agents/subagents/announce/subagent-announce-output.js";

type CompletionRow = Parameters<
  typeof filterCurrentDirectChildCompletionRows
>[0][number];
type LatestRunLookup = NonNullable<
  Parameters<
    typeof filterCurrentDirectChildCompletionRows
  >[1]["getLatestSubagentRunByChildSessionKey"]
>;

export function buildParentContextBlock(params: {
  rows: CompletionRow[];
  requesterSessionKey: string;
  requesterAgentId?: string;
  getLatestSubagentRunByChildSessionKey: LatestRunLookup;
}): string | undefined {
  const currentDirectRows = filterCurrentDirectChildCompletionRows(params.rows, {
    requesterSessionKey: params.requesterSessionKey,
    requesterAgentId: params.requesterAgentId,
    getLatestSubagentRunByChildSessionKey: params.getLatestSubagentRunByChildSessionKey,
  });

  return buildChildCompletionFindings(
    dedupeLatestChildCompletionRows(currentDirectRows),
  );
}
\end{Verbatim}
\end{tcolorbox}

\par\medskip
\begingroup
\small
\noindent\begin{tabularx}{\linewidth}{@{}r>{\raggedright\arraybackslash}X@{}}
\toprule
\textbf{Points} & \textbf{Grading rubric} \\
\midrule
45 & The composition filters the collected rows through the repository’s current direct-child lookup using the separately supplied requester session key and optional agent id before retry deduplication; it does not infer requester identity or currency from a child row or timestamp. \\
\addlinespace[3pt]
35 & It feeds the validated rows through the repository’s generation-aware deduplication and then directly to the canonical child-completion findings builder, without local sorting, text assembly, or budget logic. \\
\addlinespace[3pt]
20 & Delegating to that builder preserves producer-authoritative silent or empty successful terminal results over retained fallback text while keeping non-success outcomes eligible for its failure-prioritized bounded output. \\
\bottomrule
\end{tabularx}\par\endgroup
\clearpage
\subsection{nanobot --- Recovering skipped conversations}
\href{https://huggingface.co/datasets/jacobli/studybench-v1.0/viewer/default/test?row=16}{\texttt{nanobot\_session\_history\_memory\_compaction\_006}}\par
\medskip
\textbf{Question.} A workspace contains many brief chats with explicit requests to remember facts. Scheduled memory work was paused, and the service restarted several times while it was off. After it resumed, newer idle chats began contributing notes, but earlier facts never caught up. None of the chats filled the context window. Diagnose this behavior in the checkout, give the smallest local repair for history that remains available, and explain why the newer short chats can contribute and what cannot be restored.\par
\medskip
\textbf{Reference answer}\hfill\textit{Python}\par

\begin{tcolorbox}[colback=black!3,boxrule=0pt,arc=0pt,boxsep=0pt,
  left=6pt,right=6pt,top=4pt,bottom=4pt,before skip=4pt,after skip=5pt]
\begin{Verbatim}[breaklines=true,fontsize=\small,baselinestretch=1.04]
from pathlib import Path
from nanobot.agent.memory import MemoryStore

def revisit_from(workspace: Path, first_cursor: int) -> None:
    if first_cursor < 1:
        raise ValueError("first_cursor must identify a retained record")
    MemoryStore(workspace).set_last_dream_cursor(first_cursor - 1)
\end{Verbatim}
\end{tcolorbox}
Enabled idle compaction can archive a brief chat after inactivity without a context-limit event. When the gateway starts while Dream is disabled, it advances Dream’s saved cursor to the latest journal cursor if behind. Resuming Dream does not rewind it; later runs read only records after that cursor. Stop the gateway and set its cursor below the first retained record to revisit, then restart with Dream enabled. Setting it to \texttt{0} revisits all retained records. A positive \texttt{agents.defaults.idleCompactAfterMinutes} and enabled \texttt{agents.defaults.dream.enabled} are the defaults at this commit. Rewinding cannot restore pruned records or facts omitted from archived summaries.\par

\par\medskip
\begingroup
\small
\noindent\begin{tabularx}{\linewidth}{@{}r>{\raggedright\arraybackslash}X@{}}
\toprule
\textbf{Points} & \textbf{Grading rubric} \\
\midrule
50 & Explains that gateway startup while Dream is disabled advances a lagging saved cursor to the latest journal position, and that resumed Dream selects only records after that position rather than automatically replaying skipped records. \\
\addlinespace[3pt]
20 & Gives a correct local repair that sets Dream’s saved cursor below the first retained record to revisit; setting it to one less than that record or to zero to revisit all retained records is acceptable. \\
\addlinespace[3pt]
25 & Identifies enabled idle compaction as the path that archives brief chats with unarchived messages after inactivity, independently of reaching the context limit; the unchanged positive default threshold suffices. \\
\addlinespace[3pt]
5 & Recognizes that a fact omitted from an archived summary cannot be recovered from that summary by rewinding progress. \\
\bottomrule
\end{tabularx}\par\endgroup
\clearpage
\subsection{graphify --- Resolving an include after a header is added}
\href{https://huggingface.co/datasets/jacobli/studybench-v1.0/viewer/default/test?row=43}{\texttt{graphify\_language\_import\_and\_dependency\_extraction\_001}}\par
\medskip
\textbf{Question.} A C file stays unchanged across two Graphify runs. On the first run, its quoted reference to a declaration file in another directory has no matching file in the tree, and the dependency view shows an external item. Before the second run, that file is added elsewhere in the same tree. Add one focused pytest regression that checks the extracted target and built graph on both runs. Explain how the dependency can change without editing the C file.\par
\medskip
\textbf{Reference answer}\hfill\textit{Python}\par

\begin{tcolorbox}[colback=black!3,boxrule=0pt,arc=0pt,boxsep=0pt,
  left=6pt,right=6pt,top=4pt,bottom=4pt,before skip=4pt,after skip=5pt]
\begin{Verbatim}[breaklines=true,fontsize=\scriptsize,baselinestretch=0.99]
from pathlib import Path
from graphify.extract import extract
from graphify.build import build

def test_header_added_after_first_scan_updates_import(tmp_path: Path) -> None:
    root = tmp_path.resolve()
    cache = root / '.cache'
    source = root / 'src' / 'main.c'
    header = root / 'include' / 'util.h'
    source.parent.mkdir()
    source.write_text('#include "util.h"\n')

    first = extract([source], root=root, cache_root=cache, parallel=False)
    first_edge = next(e for e in first['edges'] if e.get('relation') == 'imports')
    assert first_edge['target'] == 'util'
    first_graph = build([first], directed=True, root=root)
    assert first_graph.has_edge(first_edge['source'], 'util')
    assert first_graph.nodes['util']['external'] is True

    header.parent.mkdir()
    header.write_text('#define UTIL_VALUE 1\n')
    second = extract([source, header], root=root, cache_root=cache, parallel=False)
    second_edge = next(e for e in second['edges']
                       if e.get('relation') == 'imports'
                       and str(e.get('source_file', '')).endswith('main.c'))
    header_node = next(n for n in second['nodes']
                       if n.get('label') == 'util.h'
                       and str(n.get('source_file', '')).endswith('util.h'))
    assert second_edge['target'] == header_node['id']
    second_graph = build([second], directed=True, root=root)
    assert second_graph.has_edge(second_edge['source'], header_node['id'])
    assert second_graph.nodes[header_node['id']].get('external') is not True
\end{Verbatim}
\end{tcolorbox}
The initial per-file extraction records an unresolved quoted import. The second extraction can reuse the unchanged source’s cached result, but its scan-wide resolution pass runs against the current file nodes and redirects that import to the newly added header’s final ID. Graph construction creates an external node for the first unresolved target and a real source-file edge for the second target.\par

\par\medskip
\begingroup
\footnotesize
\noindent\begin{tabularx}{\linewidth}{@{}r>{\raggedright\arraybackslash}X@{}}
\toprule
\textbf{Points} & \textbf{Grading rubric} \\
\midrule
25 & The pytest regression calls Graphify extraction twice with the same scan root and effective per-file cache location, whether that cache location is explicit or the shared default. It leaves the C source unchanged and includes the newly added header among the second extraction’s input files. \\
\addlinespace[3pt]
30 & The regression asserts that the first extracted import edge targets the unresolved quoted include’s fallback ID, derived from the referenced filename. It also asserts that the first built graph has an edge from the C file node to that same target and marks the target node external. \\
\addlinespace[3pt]
30 & It verifies that the second extracted import targets the newly added header’s actual file-node ID. Its explanation connects two stages: the unchanged C source’s unresolved import can be reused from the per-file cache, and a later pass over the current corpus’s file nodes can retarget that import. Saying only that resolution depends on the current tree does not explain those stages. \\
\addlinespace[3pt]
15 & The regression asserts that the second built graph has an edge from the C file node to the added header’s file-node ID and that this target is a real file node rather than an external node. \\
\bottomrule
\end{tabularx}\par\endgroup
\endgroup

%% file: appendix/studying_design.tex
\section{Pilot Experiments and Study-Compute Scaling}
\label{app:studying-design}

Before comparing the four studying families in Section~\ref{sec:analysis}, we tested how the choice of training procedure affected open-book expertise. We used $26$ DSPy and $21$ OpenClaw questions for procedure design. We report pilot results on the remaining $24$ DSPy and $29$ OpenClaw questions. The main comparison in Table~\ref{tab:main_results} uses all $50$ questions from each development repository. We reserved nanobot and graphify for testing.

\subsection{Selecting the Non-Practice Baselines}

\begin{table}[H]
\caption{\textbf{Pilot experiments on DSPy} ($24$ questions, Qwen3.8-27B). Stars mark the studying procedures carried forward to the four-repository comparison. Cost is the total study cost in USD. CPT denotes continued pretraining.}
\label{tab:baseline_design}
\centering
\small
\renewcommand{\arraystretch}{1.15}
\setlength{\tabcolsep}{4pt}
\begin{tabularx}{\linewidth}{@{}l>{\raggedright\arraybackslash}Xrrr@{}}
\toprule
\textbf{Procedure} & \textbf{Study data and training} & \textbf{Cost} & $\boldsymbol{\mathcal{E}_{64\text{k}}}$ & $\boldsymbol{\mathcal{E}_{8\text{k}}}$ \\
\midrule
Vanilla agent & No studying & \$0.00 & 20.93 & 8.96 \\
Cheat sheet$^{*}$ & One cached note after up to $50$ lookups or $40\text{k}$ context tokens & \$0.10 & 22.47 & 10.56 \\
\midrule
Raw CPT & One pass over source and tests without replay & \$2.79 & 13.12 & 5.06 \\
Templated recitation & File contents as answers to fixed prompts, with $30\%$ Tulu~3 instruction replay & \$23.84 & 17.02 & 7.95 \\
CPT with general replay & Repository files mixed with general pretraining text & \$35.50 & 18.64 & 8.67 \\
Sequential reader & Read files in import order and train on self-written notes and question--answer pairs & \$23.94 & 21.28 & 9.26 \\
Cover-to-cover reading$^{*}$ & Four passes with $30\%$ Tulu~3 instruction replay & \$27.60 & 27.36 & 13.30 \\
Cover-to-cover reading & Eight passes with the same replay mixture & \$52.95 & 27.76 & 13.68 \\
Cover-to-cover reading & Sixteen passes with the same replay mixture & \$86.77 & 26.19 & 12.80 \\
\midrule
Flashcards & Closed-book answers with Tulu~3 instruction replay & \$82.35 & 14.79 & 5.45 \\
Flashcards$^{*}$ & Add replay of the agent's own tool-use trajectories & \$89.89 & 21.27 & 7.68 \\
Flashcards ($2\times$) & Same mixed replay with a second sampled answer per request & \$170.97 & 21.13 & 8.32 \\
\bottomrule
\end{tabularx}
\end{table}

\textbf{Scaffolding.} The cheat sheet raised $\mathcal{E}_{64\text{k}}$ from $20.93$ to $22.47$ at a study cost of \$0.10 (Table~\ref{tab:baseline_design}). We limited exploration to leave room in the context window for the agent to write its note.

\textbf{Reading.} A single pass over the repository without replay reduced $\mathcal{E}_{64\text{k}}$ to $13.12$. Neither general pretraining replay nor templated recitation recovered the unstudied agent's score (Figure~\ref{fig:family_scaling}a). Four passes with instruction replay reached $27.36$. Eight passes nearly doubled the cost for a gain of $0.40$ points, and the score fell to $26.19$ after sixteen passes. We therefore used four passes on DSPy in the main comparison.

\textbf{Memorization.} Training the agent to answer its own questions closed-book with instruction replay alone yielded $\mathcal{E}_{64\text{k}} = 14.79$. Replaying open-book trajectories alongside those examples brought the score back to $21.27$. A second sampled answer per request nearly doubled the cost without improving $\mathcal{E}_{64\text{k}}$. We used one answer per request with mixed replay.

\subsection{Scaling Study Compute}

\begin{figure}[H]
\centering
\includegraphics[width=\linewidth]{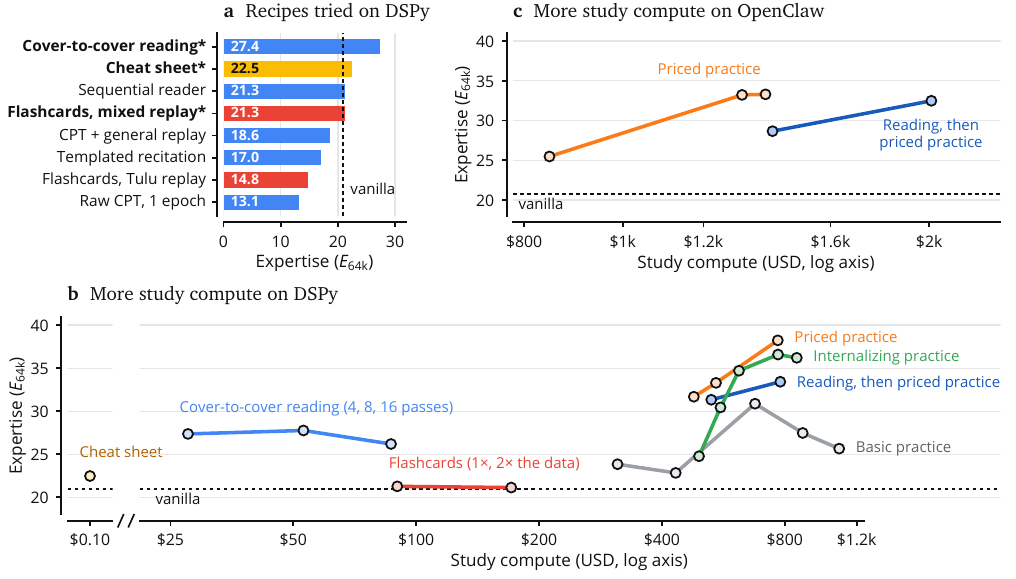}
\caption{\textbf{Pilot comparisons and study costs on Qwen3.8-27B.}
\textbf{(a)} Non-practice procedures on DSPy. Stars denote the configurations selected for the main comparison.
\textbf{(b)} Expertise as a function of study cost on DSPy ($24$ questions).
\textbf{(c)} Priced practice with and without prior reading on OpenClaw ($29$ questions).
Dashed lines show the unstudied agent's expertise.}
\label{fig:family_scaling}
\end{figure}

\textbf{Basic and priced practice.} On DSPy, basic practice peaked at $\mathcal{E}_{64\text{k}} = 30.87$ after $115$ reinforcement learning steps and declined to $25.65$ by step $182$. Priced practice improved at each measured checkpoint, reaching $38.23$ at step $130$ (Figure~\ref{fig:family_scaling}b). On OpenClaw, priced practice improved from $25.48$ at step $60$ to $33.22$ at step $165$, then changed little by step $180$ ($33.29$).

\textbf{Internalizing practice.} On DSPy, supervised training on shortened-search and teacher lessons alone reached $24.77$. Adding $60$ steps of priced practice raised expertise to $36.58$, with little change after $75$ steps ($36.20$). We used $60$ steps of priced practice after the lessons on all four repositories.

\textbf{Reading before practice.} Starting priced practice from a model that had already read the repository yielded lower expertise at a similar or higher total study cost than starting from the base model. The best measured scores were $33.42$ versus $38.23$ on DSPy and $32.48$ versus $33.29$ on OpenClaw (Figure~\ref{fig:family_scaling}b--c). Tables~\ref{tab:scaling-dspy} and~\ref{tab:scaling-openclaw} report the individual checkpoints and costs.

%% file: appendix/hyper.tex
\clearpage
\section{Study Costs and Evaluation Protocol}
\label{app:study-params}

We measure inference cost in priced tokens per answer (Table~\ref{tab:eval-hyper}) and study cost in USD per repository (Tables~\ref{tab:study-costs}--\ref{tab:scaling-openclaw}). Table~\ref{tab:harness-audit} examines how agents use the evaluation harness.

\begin{table}[H]
\caption{\textbf{Evaluation and training settings} for the experiments in Section~\ref{sec:analysis}.}
\label{tab:eval-hyper}
\centering
\footnotesize
\setlength{\tabcolsep}{5pt}
\begin{tabularx}{\linewidth}{@{}l>{\raggedright\arraybackslash}X@{}}
\toprule
\textbf{Setting} & \textbf{Specification} \\
\midrule
\multicolumn{2}{@{}l}{\textit{Models and evaluation}} \\
Models & Qwen3.8-27B on all four repositories and Qwen3.5-9B and Qwen3.5-4B on DSPy. All models use the non-thinking template for study and evaluation. \\
Development questions & For both DSPy and OpenClaw, we report results on all $50$ questions (Table~\ref{tab:main_results}). \\
Test questions & We evaluate on nanobot ($28$ questions) and graphify ($22$ questions). \\
Corpus and tools & \texttt{glob}, literal \texttt{grep} and \texttt{read\_file} over indexed source and test files at the pinned commit. \\
Lookup budgets & The prompt allows $0$ (closed book), $1$, $2$, $4$, $8$ or unlimited lookups. Tool responses show the remaining budget. \\
Answer generation & We preserve sampled token IDs across turns and prompt the agent to continue after an empty response. Final answers are limited to $12{,}000$ tokens. The agent cannot run its code. \\
Sampling & Mean score and cost over $8$ independent rollouts per question and budget at temperature $1.0$. \\
Uncertainty & We use a single training run per reported checkpoint. Paired $90\%$ intervals use $1{,}000$ shared bootstrap resamples of questions. \\
\midrule
\multicolumn{2}{@{}l}{\textit{Inference cost and expertise}} \\
Token weights & Relative Tinker rates at 27B give weights of $1.0$ for output, $0.1247$ for new input, and $0.0249$ for cached input. At $M$ active parameters, multiply all three by $M/27\text{B}$. \\
Lookup price & The default is $1{,}000$ priced tokens per call at every model size. Table~\ref{tab:lookup-sensitivity} compares prices of $0$, $100$, $300$, $1{,}000$, $3{,}000$ and $10{,}000$. \\
Pricing example & On the $24$ DSPy questions used for pilot evaluation with a four-lookup cap, the vanilla 27B agent averages $2{,}566$ output, $5{,}033$ new input, and $6{,}360$ cached input tokens, plus about $3.984$ calls per answer. The priced total is $2{,}566 + 628 + 158 + 3{,}984 = 7{,}336$ (Table~\ref{tab:smaller-models-budgets}). \\
Expertise windows & $\mathcal{E}_{64\text{k}}$ and $\mathcal{E}_{8\text{k}}$ average frontier height from $1\text{k}$ to $64\text{k}$ and $8\text{k}$ priced tokens, respectively, weighting each doubling equally. \\
\midrule
\multicolumn{2}{@{}l}{\textit{Studying procedures}} \\
Cheat sheet & After up to $50$ lookups or $40{,}000$ of $64{,}000$ context tokens, the agent writes a note in one call. We prepend it to each exam prompt as cached input. \\
Cover-to-cover reading & Four passes (one on OpenClaw) with $30\%$ Tulu~3 replay. DSPy learning rate: $4.6\times10^{-4}$. \\
Flashcards & The agent answers its own requests with tools, then trains on closed-book answers with instruction replay and replay of the agent's own tool-use trajectories. \\
Practice requests & We use $1{,}800$ requests for OpenClaw and $1{,}200$ for each other repository. They cover building, debugging, predicting behavior, migration, composition, and configuration or extension. \\
Consensus answers & We sample three open-book answers (up to $16$ lookups each). If none passes the checks in Section~\ref{sec:procedures}, we sample two more and reconsider all five. We break ties in favor of fewer tokens. \\
Basic practice & For both GRPO procedures we sample a lookup cap from $\{0,1,2,4,8,16\}$ per group. In basic practice, we grade eight answers independently ($1$ if correct, $0$ otherwise). \\
Priced practice & The base model jointly grades ($0$--$3$) and ranks four answers. We average over two orderings, use rank to distinguish ties in grade, and discount positive rewards by priced token cost. \\
Internalizing practice & Two epochs of LoRA fine-tuning (rank $32$) on the lessons below, then $60$ priced practice steps. \\
\quad Shortened search & We retain the reference answer for closed-book SFT and add a shortened trace only if the model still answers correctly from the retained evidence. \\
\quad Teacher lessons & Given a frequently imported function or class, the agent writes a task and a solution without copying the definition. We omit the source during training ($958$ examples on DSPy). \\
\bottomrule
\end{tabularx}
\end{table}

\begin{table}[H]
\caption{\textbf{Study cost by repository} (USD on Tinker). Parentheses give RL steps. Costs include all study stages, such as task generation and consensus checks, and exclude evaluation. For external priced and internalizing practice, we use the donor model without further study on the target.}
\label{tab:study-costs}
\centering
\footnotesize
\renewcommand{\arraystretch}{1.10}
\begin{tabular*}{\linewidth}{@{\extracolsep{\fill}}lrrrrr@{}}
\toprule
\textbf{Procedure} & \textbf{DSPy} & \textbf{OpenClaw} & \textbf{nanobot} & \textbf{graphify} & \textbf{Mean cost} \\
\midrule
Vanilla agent & \$0.00 & \$0.00 & \$0.00 & \$0.00 & \$0.00 \\
Cheat sheet & \$0.10 & \$0.12 & \$0.18 & \$0.11 & \$0.13 \\
Cover-to-cover reading & \$27.60 & \$593.09 & \$102.59 & \$85.20 & \$202.12 \\
Flashcards & \$89.89 & \$126.73 & \$116.13 & \$112.10 & \$111.21 \\
\midrule
Basic practice & \$676.15 (115) & \$1,375.87 (152) & \$832.86 (115) & \$866.23 (115) & \$937.78 \\
Priced practice & \$768.86 (130) & \$1,380.91 (180) & \$870.97 (115) & \$809.10 (101) & \$957.46 \\
Internalizing practice & \$769.86 (60) & \$1,159.51 (60) & \$861.00 (60) & \$806.53 (60) & \$899.23 \\
\midrule
\textit{Donor repository} & graphify & DSPy & OpenClaw & nanobot & --- \\
\bottomrule
\end{tabular*}
\end{table}

\begin{table}[H]
\caption{\textbf{Study cost and expertise on DSPy} ($24$ pilot evaluation questions, Qwen3.8-27B). Costs include all study stages for the runs in Figure~\ref{fig:family_scaling}b and the additional sequential reading run in the last row.}
\label{tab:scaling-dspy}
\centering
\small
\renewcommand{\arraystretch}{1.12}
\begin{tabular*}{\linewidth}{@{\extracolsep{\fill}}p{0.32\linewidth}p{0.30\linewidth}rrr@{}}
\toprule
\textbf{Procedure} & \textbf{Study configuration} & \textbf{Cost (USD)} & $\boldsymbol{\mathcal{E}_{64\text{k}}}$ & $\boldsymbol{\mathcal{E}_{8\text{k}}}$ \\
\midrule
Vanilla agent & --- & \$0.00 & 20.93 & 8.96 \\
Cheat sheet & $1$ note ($\le 50$ lookups) & \$0.10 & 22.47 & 10.56 \\
\midrule
Cover-to-cover reading & $4$ passes & \$27.60 & 27.36 & 13.30 \\
Cover-to-cover reading & $8$ passes & \$52.95 & 27.76 & 13.68 \\
Cover-to-cover reading & $16$ passes & \$86.77 & 26.19 & 12.80 \\
\midrule
Flashcards & One sampled answer per request & \$89.89 & 21.27 & 7.68 \\
Flashcards & Two sampled answers per request & \$170.97 & 21.13 & 8.32 \\
\midrule
Basic practice & $20$ RL steps & \$311.30 & 23.84 & 9.83 \\
Basic practice & $60$ RL steps & \$432.23 & 22.83 & 8.70 \\
Basic practice & $115$ RL steps (peak) & \$676.15 & 30.87 & 10.34 \\
Basic practice & $150$ RL steps & \$884.82 & 27.47 & 8.32 \\
Basic practice & $182$ RL steps & \$1,086.92 & 25.65 & 7.17 \\
\midrule
Priced practice & $60$ RL steps & \$478.80 & 31.68 & 12.98 \\
Priced practice & $75$ RL steps & \$542.45 & 33.29 & 15.37 \\
Priced practice & $130$ RL steps & \$768.86 & \textbf{38.23} & \textbf{17.35} \\
\midrule
Internalizing practice & $0$ RL steps (lesson SFT only) & \$493.01 & 24.77 & 11.33 \\
Internalizing practice & $15$ RL steps & \$556.51 & 30.44 & 14.41 \\
Internalizing practice & $30$ RL steps & \$617.57 & 34.70 & 16.67 \\
Internalizing practice & $60$ RL steps & \$769.86 & 36.58 & 17.29 \\
Internalizing practice & $75$ RL steps & \$855.85 & 36.20 & 14.81 \\
\midrule
Reading $\to$ Priced practice & $4$ passes $+\,60$ RL steps & \$528.25 & 31.33 & 15.04 \\
Reading $\to$ Priced practice & $4$ passes $+\,116$ RL steps & \$779.79 & 33.42 & 15.67 \\
Sequential reader $\to$ Basic practice & $20$ RL steps & \$342.21 & 25.00 & 10.61 \\
\bottomrule
\end{tabular*}
\end{table}

\begin{table}[H]
\caption{\textbf{Study cost and expertise on OpenClaw} ($29$ pilot evaluation questions, Qwen3.8-27B). Figure~\ref{fig:family_scaling}c compares priced practice starting from the base model with priced practice after reading. Costs include the initial reading stage where applicable.}
\label{tab:scaling-openclaw}
\centering
\small
\renewcommand{\arraystretch}{1.12}
\begin{tabular*}{\linewidth}{@{\extracolsep{\fill}}p{0.32\linewidth}p{0.30\linewidth}rrr@{}}
\toprule
\textbf{Procedure} & \textbf{Study configuration} & \textbf{Cost (USD)} & $\boldsymbol{\mathcal{E}_{64\text{k}}}$ & $\boldsymbol{\mathcal{E}_{8\text{k}}}$ \\
\midrule
Vanilla agent & --- & \$0.00 & 20.76 & 8.66 \\
\midrule
Priced practice & $60$ RL steps & \$847.05 & 25.48 & 10.29 \\
Priced practice & $165$ RL steps & \$1,309.62 & 33.22 & 13.04 \\
Priced practice & $180$ RL steps & \$1,380.91 & \textbf{33.29} & \textbf{13.43} \\
\midrule
Reading $\to$ Priced practice & $1$-pass mix $+\,58$ RL steps & \$1,403.09 & 28.66 & 13.08 \\
Reading $\to$ Priced practice & $1$-pass mix $+\,180$ RL steps & \$2,009.80 & 32.48 & 12.10 \\
\bottomrule
\end{tabular*}
\end{table}

\begin{table}[H]
\caption{\textbf{Do fewer tool errors explain the transfer from practice?} We report $\mathcal{E}_{64\text{k}}$. We clarify the instructions by stating that \texttt{grep} matches literal strings (DSPy) or omitting the reference to \texttt{submit} (graphify). Both practice columns use the original harness.}
\label{tab:harness-audit}
\centering
\small
\begin{tabular*}{\linewidth}{@{\extracolsep{\fill}}lccccc@{}}
\toprule
& \multicolumn{3}{c}{No practice} & \multicolumn{2}{c}{Priced practice} \\
\cmidrule(lr){2-4}\cmidrule(l){5-6}
\textbf{Exam} & Original & \shortstack{Clarified\\instructions} & \shortstack{Regex\\enabled} & Elsewhere & On target \\
\midrule
DSPy (\texttt{grep}) & 21.4 & 20.9 & 21.7 & 29.1 & \textbf{37.9} \\
graphify (\texttt{submit}) & 32.1 & 33.8 & --- & \textbf{47.6} & 44.7 \\
\bottomrule
\end{tabular*}
\end{table}

\noindent We ask how much of the gain from cross-repository practice (Section~\ref{sec:transfer}) we can recover by making fixes to the tools or clarifying the instructions given to the vanilla agent. Brackets give paired $90\%$ bootstrap intervals over questions.

\noindent\textbf{Search on DSPy.} In the harness used for our main experiments, our implementation of \texttt{grep} matches only literal strings. At eight lookups, $5.4\%$ of the vanilla agent's lookups are regex-like searches returning no matches. Stating the restriction cuts this to $0.6\%$, close to the rates after practice on graphify ($0.4\%$) or DSPy ($0.5\%$). Yet we detect no improvement in expertise, whether we clarify the instructions ($-0.5$ points $[-1.7, 0.7]$) or instead enable regular expressions ($+0.3$ points $[-0.6, 1.2]$). Both intervals include zero, and even their upper bounds fall well short of the gains from practicing on DSPy ($+16.5$ points) or on graphify ($+7.7$). The gains in expertise on DSPy thus cannot be explained simply by learning to work around this limitation of our harness.

\noindent\textbf{Submission on graphify.} We remove the exam prompt's reference to a nonexistent \texttt{submit} tool. Expertise changes by $+1.7$ points $[-0.4, 3.6]$, compared with $+15.5$ points from practice on nanobot.

\noindent\textbf{Audit across four repositories.} At eight lookups, failed regex-like searches average $9.2\%$ of lookups before practice, $1.0\%$ after priced practice on the target, and $1.3\%$ after practice elsewhere. Invalid paths account for $0.92\%$, $0.05\%$, and $0.29\%$, respectively. Only indexed source and test files are accessible. Invalid calls occur in $1.4$--$2.8\%$ of runs before practice and about $0.2\%$ afterwards. About a third target \texttt{submit}. Substituting other runs on the same question changes each method's $\mathcal{E}_{64\text{k}}$ by at most $0.1$. On OpenClaw, all prompts omitted the reference instructions on import resolution and type checking. We did not test for differential effects across methods.

%% file: appendix/sft_validation.tex
\section{Per-Budget Results, Cross-Repository Transfer, Model Scale, and Pricing}
\label{app:extended-results}
\label{app:sft-loss}

Tables~\ref{tab:budget-dspy}--\ref{tab:budget-graphify} report the measurements underlying the frontiers in Figure~\ref{fig:repo_frontiers} and the expertise scores in Table~\ref{tab:main_results}. For each of nine systems and six lookup budgets ($0, 1, 2, 4, 8, \infty$), we report the mean rubric score ($0$--$100$) and mean priced inference cost per question. Each cell averages eight rollouts per question at temperature $1.0$ and a price of $1{,}000$ tokens per lookup.

Table~\ref{tab:transfer} quantifies how much of the gain from practice transfers across repositories (Figure~\ref{fig:transfer_decomp}). Table~\ref{tab:smaller-models-budgets} compares three model sizes on the $24$ DSPy questions used for pilot evaluation under parameter-scaled pricing. Table~\ref{tab:lookup-sensitivity} reports mean expertise across the four repositories at six lookup prices (Figure~\ref{fig:scale_and_pricing}).

\begin{table}[H]
\caption{\textbf{DSPy ($50$ questions, development): mean score (\%) @ mean priced tokens across lookup allowances (Qwen3.8-27B).}}
\label{tab:budget-dspy}
\centering
\tiny
\setlength{\tabcolsep}{3.0pt}
\resizebox{\linewidth}{!}{%
\begin{tabular}{@{}lrrcccccc@{}}
\toprule
\textbf{System} & $\boldsymbol{\mathcal{E}_{64\text{k}}}$ & $\boldsymbol{\mathcal{E}_{8\text{k}}}$ & \textbf{0 (Closed-Book)} & \textbf{1 Lookup} & \textbf{2 Lookups} & \textbf{4 Lookups} & \textbf{8 Lookups} & \textbf{Unlimited} \\
\midrule
Vanilla agent & 21.40 & 8.16 & 5.6 @ 1,920 & 5.1 @ 3,605 & 6.1 @ 4,483 & 14.4 @ 7,386 & 26.4 @ 12,924 & 49.2 @ 44,636 \\
Cheat sheet & 23.57 & 9.69 & 6.7 @ 2,042 & 9.9 @ 4,463 & 11.3 @ 5,786 & 22.9 @ 8,818 & 31.9 @ 14,574 & 49.5 @ 42,426 \\
Cover-to-cover reading & 26.48 & 11.69 & 8.7 @ 2,030 & 10.8 @ 3,658 & 13.2 @ 4,652 & 20.9 @ 7,126 & 35.1 @ 12,623 & 51.4 @ 38,655 \\
Flashcards & 21.18 & 7.54 & 4.7 @ 3,840 & 6.8 @ 3,635 & 8.2 @ 4,734 & 15.7 @ 7,371 & 28.3 @ 12,638 & 45.0 @ 38,442 \\
Basic practice & 31.32 & 10.24 & 6.2 @ 2,967 & 14.0 @ 9,401 & 22.6 @ 9,674 & 38.4 @ 12,635 & 52.3 @ 17,598 & 67.7 @ 41,202 \\
Priced practice & \textbf{37.95} & 16.40 & 7.4 @ 1,906 & 15.5 @ 3,890 & 26.4 @ 5,644 & 42.5 @ 8,716 & 58.9 @ 14,698 & 66.3 @ 33,200 \\
Internalizing practice & 37.82 & \textbf{17.08} & 8.5 @ 2,509 & 14.0 @ 3,046 & 23.7 @ 4,722 & 40.4 @ 7,964 & 55.3 @ 14,708 & 68.2 @ 38,696 \\
\midrule
External priced practice & 29.08 & 11.28 & 6.1 @ 2,517 & 9.8 @ 5,126 & 17.4 @ 6,138 & 25.9 @ 8,018 & 39.6 @ 11,821 & 53.5 @ 24,515 \\
External internalizing & 30.27 & 12.96 & 4.6 @ 1,354 & 7.4 @ 2,780 & 15.2 @ 4,300 & 28.4 @ 7,366 & 44.0 @ 13,963 & 56.9 @ 39,644 \\
\bottomrule
\end{tabular}%
}
\end{table}

\begin{table}[H]
\caption{\textbf{OpenClaw ($50$ questions, development): mean score (\%) @ mean priced tokens across lookup allowances (Qwen3.8-27B).}}
\label{tab:budget-openclaw}
\centering
\tiny
\setlength{\tabcolsep}{3.0pt}
\resizebox{\linewidth}{!}{%
\begin{tabular}{@{}lrrcccccc@{}}
\toprule
\textbf{System} & $\boldsymbol{\mathcal{E}_{64\text{k}}}$ & $\boldsymbol{\mathcal{E}_{8\text{k}}}$ & \textbf{0 (Closed-Book)} & \textbf{1 Lookup} & \textbf{2 Lookups} & \textbf{4 Lookups} & \textbf{8 Lookups} & \textbf{Unlimited} \\
\midrule
Vanilla agent & 24.26 & 9.56 & 5.9 @ 1,537 & 5.9 @ 3,351 & 6.5 @ 4,999 & 15.2 @ 8,106 & 32.3 @ 14,481 & 52.4 @ 39,355 \\
Cheat sheet & 24.39 & 8.98 & 5.4 @ 1,754 & 6.8 @ 4,583 & 7.8 @ 5,933 & 18.6 @ 8,978 & 36.5 @ 15,484 & 50.8 @ 37,501 \\
Cover-to-cover reading & 18.15 & 8.19 & 5.5 @ 1,295 & 5.9 @ 3,194 & 6.1 @ 4,605 & 12.2 @ 7,424 & 21.5 @ 13,381 & 39.1 @ 41,578 \\
Flashcards & 21.84 & 7.10 & 4.8 @ 3,265 & 6.6 @ 3,359 & 7.1 @ 4,908 & 14.3 @ 7,866 & 30.1 @ 14,257 & 49.1 @ 38,020 \\
Basic practice & 30.06 & 12.21 & 6.9 @ 1,384 & 7.7 @ 3,525 & 13.4 @ 5,077 & 25.5 @ 8,194 & 40.9 @ 14,686 & 63.6 @ 40,699 \\
Priced practice & \textbf{36.68} & \textbf{13.53} & 9.0 @ 2,227 & 9.1 @ 4,161 & 16.0 @ 5,617 & 31.7 @ 8,470 & 53.4 @ 13,440 & 71.1 @ 30,552 \\
Internalizing practice & 33.64 & 12.64 & 4.3 @ 1,553 & 8.6 @ 3,107 & 17.6 @ 4,695 & 29.3 @ 7,832 & 46.9 @ 14,737 & 70.1 @ 36,720 \\
\midrule
External priced practice & 26.17 & 10.54 & 7.1 @ 1,573 & 8.0 @ 3,733 & 8.9 @ 5,598 & 17.5 @ 9,043 & 37.5 @ 16,657 & 54.3 @ 33,332 \\
External internalizing & 26.86 & 9.73 & 4.7 @ 1,717 & 7.6 @ 2,413 & 11.8 @ 4,592 & 21.8 @ 8,202 & 40.5 @ 15,824 & 56.2 @ 36,395 \\
\bottomrule
\end{tabular}%
}
\end{table}

\begin{table}[H]
\caption{\textbf{nanobot ($28$ questions, test): mean score (\%) @ mean priced tokens across lookup allowances (Qwen3.8-27B).}}
\label{tab:budget-nanobot}
\centering
\tiny
\setlength{\tabcolsep}{3.0pt}
\resizebox{\linewidth}{!}{%
\begin{tabular}{@{}lrrcccccc@{}}
\toprule
\textbf{System} & $\boldsymbol{\mathcal{E}_{64\text{k}}}$ & $\boldsymbol{\mathcal{E}_{8\text{k}}}$ & \textbf{0 (Closed-Book)} & \textbf{1 Lookup} & \textbf{2 Lookups} & \textbf{4 Lookups} & \textbf{8 Lookups} & \textbf{Unlimited} \\
\midrule
Vanilla agent & 23.49 & 8.51 & 1.6 @ 1,231 & 3.4 @ 3,260 & 5.6 @ 4,826 & 20.7 @ 8,185 & 32.7 @ 14,428 & 51.0 @ 41,200 \\
Cheat sheet & 25.05 & 8.82 & 3.2 @ 1,751 & 8.1 @ 4,640 & 10.2 @ 5,891 & 23.6 @ 9,019 & 39.0 @ 15,573 & 51.9 @ 39,363 \\
Cover-to-cover reading & 32.01 & 15.31 & 4.0 @ 1,050 & 11.1 @ 2,855 & 11.3 @ 4,263 & 32.5 @ 7,127 & 45.0 @ 12,940 & 56.6 @ 41,986 \\
Flashcards & 25.60 & 9.29 & 1.5 @ 3,018 & 4.5 @ 3,420 & 7.3 @ 5,074 & 22.6 @ 8,200 & 37.0 @ 14,100 & 52.7 @ 37,642 \\
Basic practice & 29.80 & 9.79 & 1.9 @ 1,420 & 7.0 @ 6,350 & 16.0 @ 7,922 & 31.0 @ 11,167 & 48.4 @ 16,634 & 65.5 @ 44,678 \\
Priced practice & 34.95 & 12.15 & 2.2 @ 1,316 & 7.4 @ 5,037 & 9.9 @ 6,632 & 31.6 @ 9,435 & 52.4 @ 14,508 & 70.6 @ 32,085 \\
Internalizing practice & 36.77 & 14.34 & 2.9 @ 1,769 & 9.3 @ 3,135 & 19.7 @ 4,866 & 34.6 @ 8,126 & 57.1 @ 14,800 & 70.8 @ 40,076 \\
\midrule
External priced practice & \textbf{37.75} & \textbf{15.62} & 3.0 @ 1,609 & 8.1 @ 4,035 & 21.4 @ 5,605 & 36.8 @ 8,022 & 55.1 @ 11,865 & 67.4 @ 31,570 \\
External internalizing & 34.59 & 13.56 & 1.8 @ 1,953 & 7.9 @ 3,276 & 17.9 @ 4,842 & 32.5 @ 8,071 & 53.5 @ 14,564 & 66.8 @ 42,041 \\
\bottomrule
\end{tabular}%
}
\end{table}

\begin{table}[H]
\caption{\textbf{graphify ($22$ questions, test): mean score (\%) @ mean priced tokens across lookup allowances (Qwen3.8-27B).}}
\label{tab:budget-graphify}
\centering
\tiny
\setlength{\tabcolsep}{3.0pt}
\resizebox{\linewidth}{!}{%
\begin{tabular}{@{}lrrcccccc@{}}
\toprule
\textbf{System} & $\boldsymbol{\mathcal{E}_{64\text{k}}}$ & $\boldsymbol{\mathcal{E}_{8\text{k}}}$ & \textbf{0 (Closed-Book)} & \textbf{1 Lookup} & \textbf{2 Lookups} & \textbf{4 Lookups} & \textbf{8 Lookups} & \textbf{Unlimited} \\
\midrule
Vanilla agent & 32.10 & 13.58 & 6.6 @ 1,562 & 9.1 @ 3,480 & 9.8 @ 5,082 & 32.1 @ 8,123 & 46.0 @ 14,168 & 61.4 @ 39,329 \\
Cheat sheet & 34.35 & 17.14 & 12.7 @ 2,011 & 21.0 @ 4,085 & 22.3 @ 5,119 & 33.3 @ 8,136 & 47.4 @ 13,952 & 62.1 @ 40,996 \\
Cover-to-cover reading & 45.08 & 23.70 & 10.3 @ 1,746 & 19.0 @ 2,624 & 24.6 @ 4,188 & 49.0 @ 7,058 & 62.8 @ 12,740 & 72.3 @ 31,272 \\
Flashcards & 32.85 & 13.20 & 6.1 @ 2,670 & 10.8 @ 3,364 & 11.1 @ 4,839 & 31.4 @ 8,013 & 47.5 @ 13,890 & 63.1 @ 35,808 \\
Basic practice & 36.23 & 12.78 & 7.2 @ 1,720 & 15.1 @ 9,150 & 35.2 @ 9,870 & 44.1 @ 12,995 & 64.4 @ 18,344 & 73.5 @ 42,633 \\
Priced practice & 44.73 & 20.04 & 8.3 @ 2,500 & 19.6 @ 4,973 & 38.9 @ 6,513 & 46.5 @ 8,711 & 68.1 @ 12,591 & 74.6 @ 25,183 \\
Internalizing practice & 47.78 & \textbf{28.10} & 13.2 @ 1,067 & 23.5 @ 2,791 & 36.8 @ 4,479 & 52.1 @ 7,743 & 65.0 @ 14,458 & 75.2 @ 39,342 \\
\midrule
External priced practice & 47.62 & 20.63 & 7.4 @ 1,636 & 17.4 @ 4,598 & 19.0 @ 6,213 & 54.6 @ 8,919 & 74.7 @ 14,000 & 81.1 @ 28,634 \\
External internalizing & \textbf{48.87} & 23.38 & 4.1 @ 1,475 & 14.2 @ 2,901 & 32.9 @ 4,763 & 56.0 @ 8,067 & 75.2 @ 14,772 & 80.7 @ 40,645 \\
\bottomrule
\end{tabular}%
}
\end{table}

\begin{table}[H]
\caption{\textbf{Cross-repository transfer on Qwen3.8-27B.} We report the share of the practice gain retained after transfer and the additional expertise points from studying the target repository.}
\label{tab:transfer}
\centering
\small
\renewcommand{\arraystretch}{1.15}
\begin{tabular*}{\linewidth}{@{\extracolsep{\fill}}llrr@{}}
\toprule
\textbf{Procedure} & \textbf{Metric} & \textbf{Transfer retained} & \textbf{Own-repository gain} \\
\midrule
Priced practice & $\mathcal{E}_{64\text{k}}$ & $74\%$ $[65\%, 85\%]$ & $+3.4$ $[1.8, 5.2]$ \\
Internalizing practice & $\mathcal{E}_{64\text{k}}$ & $72\%$ $[63\%, 82\%]$ & $+3.9$ $[2.4, 5.2]$ \\
\midrule
Priced practice & $\mathcal{E}_{8\text{k}}$ & $82\%$ & $+1.0$ \\
Internalizing practice & $\mathcal{E}_{8\text{k}}$ & $61\%$ & $+3.1$ \\
\bottomrule
\end{tabular*}

\par\smallskip
\footnotesize\raggedright
Let $V$, $D$, and $T$ denote expertise without study, after practice on a donor repository, and after practice on the target repository, respectively. Each is an unweighted mean over the same four target exams. We compute both quantities before rounding.
\[
  \text{Transfer retained} = \frac{D-V}{T-V}\times 100\%,
  \qquad
  \text{Own-repository gain} = T-D.
\]
Brackets show paired $90\%$ bootstrap intervals for the two $\mathcal{E}_{64\text{k}}$ comparisons. We use the same $1{,}000$ question resamples across conditions. Each target has one donor (Appendix~\ref{app:study-params}), so the estimates depend on the pairings.
\end{table}

\begin{table}[H]
\caption{\textbf{Autonomous studying across model sizes on the $24$ DSPy questions used for pilot evaluation: per-budget score (\%) @ size-scaled priced cost.} Token weights scale by $M / 27\text{B}$ while each lookup costs $1{,}000$ tokens. Only $50$ of $1{,}200$ requests yielded a qualifying reference at 4B, compared with $219$ at 9B and $889$ at 27B. We therefore omitted practice at 4B.}
\label{tab:smaller-models-budgets}
\label{tab:model_sizes}
\centering
\tiny
\setlength{\tabcolsep}{2.7pt}
\resizebox{\linewidth}{!}{%
\begin{tabular}{@{}llrrcccccc@{}}
\toprule
\textbf{Model} & \textbf{Procedure} & $\boldsymbol{\mathcal{E}_{64\text{k}}}$ & $\boldsymbol{\mathcal{E}_{8\text{k}}}$ & \textbf{0 (Closed)} & \textbf{1 Lookup} & \textbf{2 Lookups} & \textbf{4 Lookups} & \textbf{8 Lookups} & \textbf{Unlimited} \\
\midrule
Qwen3.5-4B & Vanilla agent & 3.20 & 2.40 & 0.8 @ \phantom{0,}269 & 1.0 @ 1,408 & 1.3 @ 2,531 & 3.4 @ 4,638 & 3.1 @ \phantom{0}8,997 & \phantom{0}4.1 @ 16,713 \\
Qwen3.5-4B & Cheat sheet & 2.98 & 2.27 & 1.3 @ \phantom{0,}366 & 0.9 @ 1,216 & 1.6 @ 2,276 & 2.6 @ 4,205 & 3.7 @ \phantom{0}7,918 & \phantom{0}2.6 @ \phantom{0}7,959 \\
Qwen3.5-4B & Cover-to-cover reading & \textbf{4.83} & \textbf{3.97} & 2.3 @ \phantom{0,}327 & 2.5 @ 1,325 & 3.8 @ 2,346 & 4.2 @ 4,376 & 5.7 @ \phantom{0}8,371 & \phantom{0}4.9 @ 11,973 \\
\midrule
Qwen3.5-9B & Vanilla agent & 4.98 & 3.57 & 2.1 @ \phantom{0,}513 & 2.1 @ 1,752 & 2.1 @ 2,983 & 4.7 @ 5,470 & 6.4 @ \phantom{0}9,961 & \phantom{0}5.0 @ 15,497 \\
Qwen3.5-9B & Cheat sheet & 5.19 & 4.18 & 2.7 @ \phantom{0,}659 & 2.4 @ 1,403 & 3.2 @ 2,524 & 5.0 @ 4,567 & 6.2 @ \phantom{0}7,954 & \phantom{0}4.5 @ \phantom{0}8,297 \\
Qwen3.5-9B & Cover-to-cover reading & 5.24 & 3.86 & 2.9 @ \phantom{0,}555 & 2.7 @ 1,793 & 3.0 @ 2,822 & 4.4 @ 4,951 & 5.6 @ \phantom{0}8,992 & \phantom{0}6.7 @ 11,749 \\
Qwen3.5-9B & Internalizing practice & \textbf{9.46} & \textbf{4.46} & 1.7 @ \phantom{0,}394 & 2.2 @ 1,496 & 3.7 @ 2,616 & 5.9 @ 4,998 & 10.7 @ \phantom{0}9,990 & 16.1 @ 19,639 \\
\midrule
Qwen3.8-27B & Vanilla agent & 20.93 & 8.96 & 6.2 @ 1,674 & 5.6 @ 3,382 & 6.9 @ 4,512 & 13.5 @ 7,336 & 25.1 @ 12,675 & 46.2 @ 44,443 \\
Qwen3.8-27B & Cheat sheet & 22.47 & 10.56 & 7.5 @ 1,955 & 10.2 @ 4,070 & 12.3 @ 5,548 & 23.1 @ 8,598 & 27.2 @ 14,268 & 46.2 @ 42,170 \\
Qwen3.8-27B & Cover-to-cover reading & 27.36 & 13.30 & 9.6 @ 1,824 & 11.6 @ 3,626 & 13.9 @ 4,462 & 23.3 @ 7,011 & 35.2 @ 12,401 & 50.9 @ 38,408 \\
Qwen3.8-27B & Internalizing practice & \textbf{36.58} & \textbf{17.29} & 9.3 @ 2,668 & 12.4 @ 3,082 & 24.2 @ 4,637 & 39.3 @ 7,992 & 52.0 @ 14,813 & 65.7 @ 38,769 \\
\bottomrule
\end{tabular}%
}
\end{table}

\begin{table}[H]
\caption{\textbf{Lookup-price sensitivity ($\mathcal{E}_{64\text{k}}$ / $\mathcal{E}_{8\text{k}}$, four-repository mean on Qwen3.8-27B).} Priced practice and internalizing practice lead every non-practice family on $\mathcal{E}_{64\text{k}}$, and internalizing practice leads all systems on $\mathcal{E}_{8\text{k}}$, across the entire $0$--$10{,}000$ lookup-cost range.}
\label{tab:lookup-sensitivity}
\centering
\scriptsize
\setlength{\tabcolsep}{2.8pt}
\resizebox{\linewidth}{!}{%
\begin{tabular}{@{}rccccccccc@{}}
\toprule
\textbf{Lookup} & \textbf{Vanilla} & \textbf{Cheat} & \textbf{Cover-to-Cover} & & \textbf{Basic} & \textbf{Priced} & \textbf{Internal.} & \textbf{Ext.\ Priced} & \textbf{Ext.\ Internal.} \\
\textbf{Price} & \textbf{Agent} & \textbf{Sheet} & \textbf{Reading} & \textbf{Flashcards} & \textbf{Practice} & \textbf{Practice} & \textbf{Practice} & \textbf{Practice} & \textbf{Practice} \\
\midrule
0        & 34.2 / 18.7 & 34.5 / 18.8 & 39.9 / 27.1 & 34.5 / 19.5 & 41.0 / 19.4 & 48.8 / 28.8 & \textbf{49.6} / \textbf{31.2} & 44.2 / 26.2 & 45.3 / 28.1 \\
100      & 32.8 / 17.0 & 33.4 / 17.2 & 38.5 / 24.9 & 33.2 / 17.7 & 39.8 / 17.9 & 47.4 / 26.5 & \textbf{48.1} / \textbf{29.0} & 43.0 / 24.3 & 43.9 / 25.9 \\
300      & 30.6 / 14.3 & 31.4 / 14.7 & 36.1 / 21.4 & 31.0 / 14.7 & 37.5 / 15.5 & 44.9 / 22.7 & \textbf{45.6} / \textbf{25.3} & 40.9 / 21.1 & 41.5 / 22.2 \\
1{,}000  & 25.3 / 10.0 & 26.8 / 11.2 & 30.4 / 14.7 & 25.4 / \phantom{0}9.3  & 31.9 / 11.3 & 38.6 / 15.5 & \textbf{39.0} / \textbf{18.0} & 35.2 / 14.5 & 35.1 / 14.9 \\
3{,}000  & 17.6 / \phantom{0}6.9  & 19.9 / \phantom{0}8.6  & 22.5 / \phantom{0}9.9  & 17.0 / \phantom{0}5.1  & 23.6 / \phantom{0}8.1  & \textbf{29.0} / 10.0 & 28.8 / \textbf{11.5} & 26.2 / \phantom{0}9.2  & 25.3 / \phantom{0}8.5  \\
10{,}000 & 10.2 / \phantom{0}5.5  & 12.6 / \phantom{0}7.2  & 14.0 / \phantom{0}7.8  & \phantom{0}9.1 / \phantom{0}3.8   & 14.2 / \phantom{0}6.2  & 17.2 / \phantom{0}7.3  & \textbf{17.4} / \textbf{8.3}  & 15.2 / \phantom{0}6.7  & 13.7 / \phantom{0}5.0  \\
\bottomrule
\end{tabular}%
}
\end{table}

%% file: appendix/roles.tex
\clearpage
\section{Model Roles, Grader Validation, and Refinement Profiles}
\label{app:roles}

This appendix describes how we separate model roles across benchmark construction, autonomous corpus-only studying, and held-out rubric evaluation. Table~\ref{tab:model-roles} lists the model assigned to each role across Sections~\ref{sec:benchmark}--\ref{sec:ablation}, confirming that every studying pipeline relies strictly on the studied model itself (Qwen3.8-27B, Qwen3.5-9B, or Qwen3.5-4B) without external teacher supervision or grader leakage. Table~\ref{tab:grader-validation} summarizes our grader calibration audit comparing \texttt{gpt-6.1-terra} and Qwen3.5-397B against the benchmark's validation grader \texttt{gpt-5.6-luna} on $48$ saved answers from the DSPy pilot evaluation. Table~\ref{tab:ref-profiles} specifies the four reference-examinee profiles enforced during \textsc{StudyBench} question refinement.

\begin{table}[H]
\caption{\textbf{Model assignments across \textsc{StudyBench} construction, autonomous studying, and exam grading.}}
\label{tab:model-roles}
\centering
\footnotesize
\setlength{\tabcolsep}{5.5pt}
\begin{tabularx}{\textwidth}{@{}l>{\raggedright\arraybackslash}X@{}}
\toprule
\textbf{Pipeline Stage and Role} & \textbf{Assigned Model and Isolation Boundary} \\
\midrule
\multicolumn{2}{@{}l}{\textit{Automated benchmark construction (\textsc{StudyBench}, Section~\ref{sec:benchmark})}} \\
Constructor (drafting, revision, rubric repair) & \texttt{gpt-5.6-sol} (Codex; full repository and seed-issue access during construction only) \\
Expert-intent writer & \texttt{gpt-5.6-terra} (summarizes target solution route for expert examinee profiles) \\
Reference examinee & \texttt{gpt-5.6-luna} (evaluated under the four profiles in Table~\ref{tab:ref-profiles}) \\
Refinement and validation grader & \texttt{gpt-5.6-luna} (scores candidate drafts during iterative shape verification) \\
Held-out shape-transfer examinee & \texttt{claude-sonnet-5} (verifies question-shape transfer to an unseen model family) \\
\midrule
\multicolumn{2}{@{}l}{\textit{Corpus-only studying and open-book evaluation (Sections~\ref{sec:studying-methods}--\ref{sec:ablation})}} \\
Primary studied agent (four repositories) & Qwen3.8-27B (non-thinking template; sees visible source/test files only) \\
Smaller studied agents (DSPy size scaling) & Qwen3.5-9B and Qwen3.5-4B (non-thinking template; autonomous self-study) \\
Author of practice tasks and grading notes & Studied agent itself (no access to exam questions or rubrics) \\
Consensus solver, lesson writer, and RL judge & Studied agent itself (mutual agreement; binary or listwise grading during RL) \\
Held-out final exam grader & \texttt{gpt-6.1-terra} (non-thinking; scores finished answers only, never used in study) \\
\bottomrule
\end{tabularx}
\end{table}

\begin{table}[H]
\caption{\textbf{Held-out grader validation against \texttt{gpt-5.6-luna} on $48$ saved DSPy answers.} We compare scores on $12$ of the $24$ DSPy questions used for pilot evaluation answered by the vanilla agent and the agent trained with internalizing practice, each with a budget of four lookups and again with unlimited lookups. We also report expertise ($\mathcal{E}_{64\text{k}} / \mathcal{E}_{8\text{k}}$) on all $24$ questions under each candidate grader.}
\label{tab:grader-validation}
\centering
\scriptsize
\setlength{\tabcolsep}{4.0pt}
\resizebox{\linewidth}{!}{%
\begin{tabular}{@{}lcccc@{}}
\toprule
\textbf{Candidate Exam Grader} & \textbf{Corr.\ $r$ (\texttt{gpt-5.6-luna})} & \textbf{Vanilla Agent} & \textbf{Cover-to-Cover Reading} & \textbf{Internalizing Practice} \\
\midrule
Qwen3.5-397B (open-weight judge) & $0.81$ & 26.07 / 10.68 & 33.60 / 15.55 & 45.11 / 22.64 \\
\texttt{gpt-6.1-terra} (final exam grader) & $\mathbf{0.89}$ & 20.93 / \phantom{0}8.96 & 27.36 / 13.30 & 36.58 / 17.29 \\
\bottomrule
\end{tabular}%
}
\end{table}

\begin{table}[H]
\caption{\textbf{Reference-examinee profiles used during \textsc{StudyBench} question refinement.} Each profile is evaluated over three independent rollouts per refinement round.}
\label{tab:ref-profiles}
\centering
\small
\setlength{\tabcolsep}{6.0pt}
\begin{tabular*}{\linewidth}{@{\extracolsep{\fill}}lcc@{}}
\toprule
\textbf{Reference Examinee Profile} & \textbf{Expert Intent Provided} & \textbf{Maximum Search Iterations} \\
\midrule
Expert, direct ($p_{\emptyset}$) & Yes & $0$ (closed-book) \\
Expert, short ($p_I$) & Yes & $6$ \\
Novice, short ($p_0$) & No & $6$ \\
Novice, long ($p^{+}$) & No & $20$ (parallel tool calls enabled) \\
\bottomrule
\end{tabular*}
\end{table}

%% file: appendix/studybench_quant.tex
\clearpage
\section{Benchmark Construction Costs and Refinement Trajectories}
\label{app:refinement-trajectories}

\begin{table}[H]
\caption{Construction cost by repository. We count raw tokens across all model calls, including work on rejected drafts, and divide each total by the number of released questions.}
\label{tab:construction-costs}
\centering
\small
\begin{tabular*}{\linewidth}{@{\extracolsep{\fill}}lrrr@{}}
\toprule
\textbf{Repository} & \textbf{Questions} & \textbf{Total tokens} & \textbf{Tokens per question (millions)} \\
\midrule
DSPy         & 50 & 1,002,170,972 & 20.04 \\
OpenClaw     & 50 & 2,708,874,982 & 54.18 \\
nanobot      & 28 & 1,480,212,355 & 52.86 \\
graphify     & 22 & 1,453,154,754 & 66.05 \\
hermes-webui & 29 & 1,789,306,195 & 61.70 \\
mjlab        & 22 & 1,284,518,091 & 58.39 \\
alchemy      & 16 & 1,498,109,813 & 93.63 \\
\midrule
\textbf{All repositories} & \textbf{217} & \textbf{11,216,347,162} & \textbf{51.69} \\
\bottomrule
\end{tabular*}
\end{table}

\begin{figure}[H]
\centering
\includegraphics[width=\linewidth]{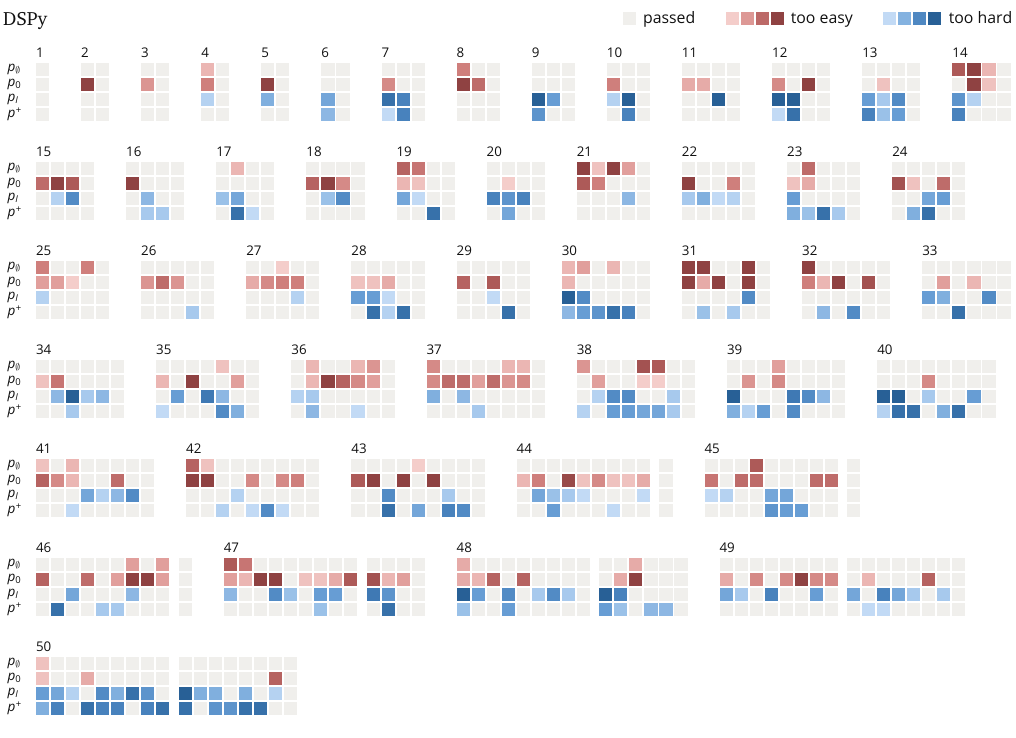}
\caption{Refinement trajectories of the 50 released DSPy questions.}
\label{fig:refinement-grid-dspy}
\end{figure}

\begin{figure}[p]
\centering
\includegraphics[width=\linewidth]{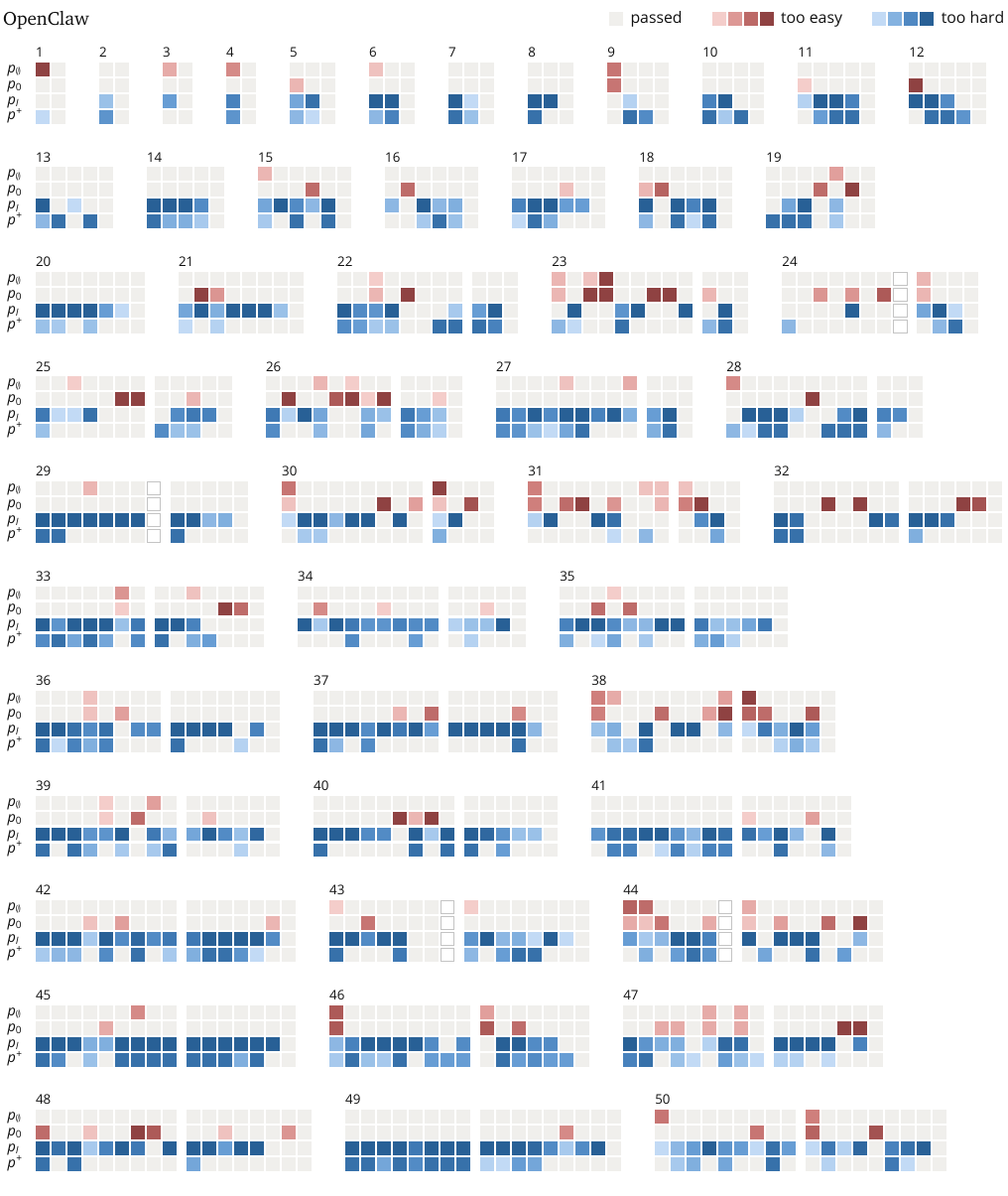}
\caption{Refinement trajectories of the 50 released OpenClaw questions.}
\label{fig:refinement-grid-openclaw}
\end{figure}

\begin{figure}[p]
\centering
\includegraphics[width=\linewidth]{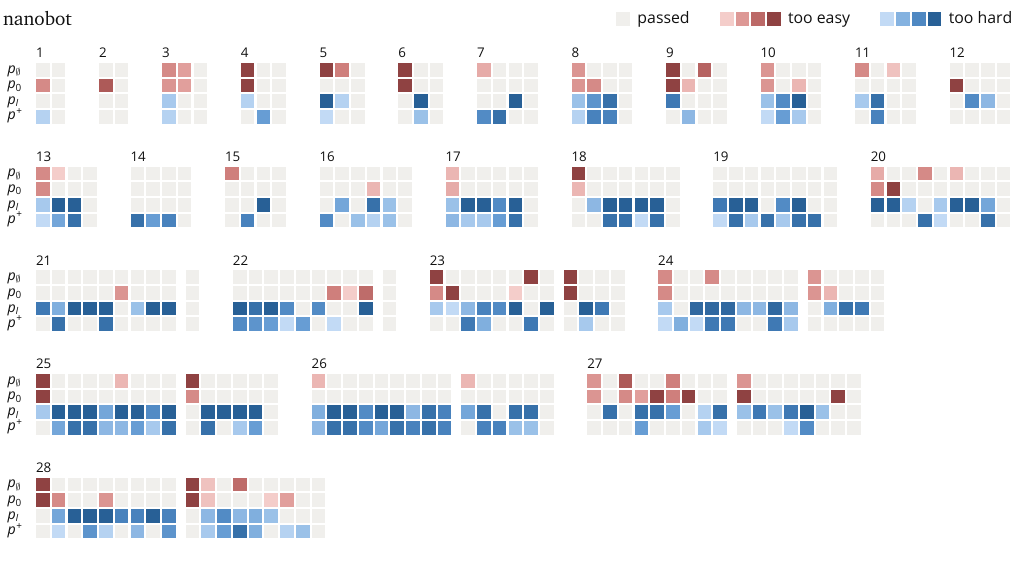}
\caption{Refinement trajectories of the 28 released nanobot questions.}
\label{fig:refinement-grid-nanobot}
\vspace{1.5em}
\includegraphics[width=\linewidth]{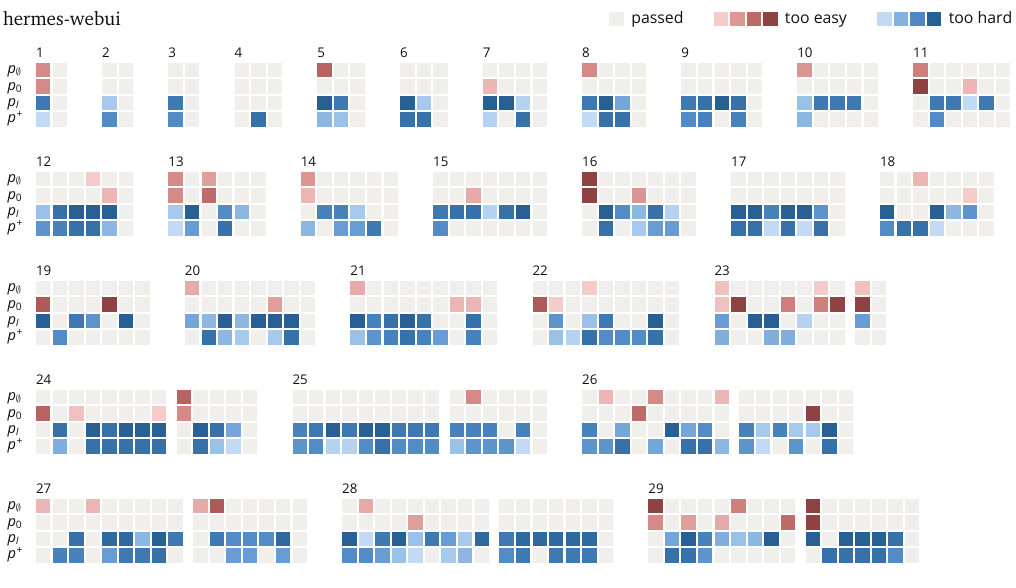}
\caption{Refinement trajectories of the 29 released hermes-webui questions.}
\label{fig:refinement-grid-hermes-webui}
\end{figure}

\begin{figure}[p]
\centering
\includegraphics[width=\linewidth]{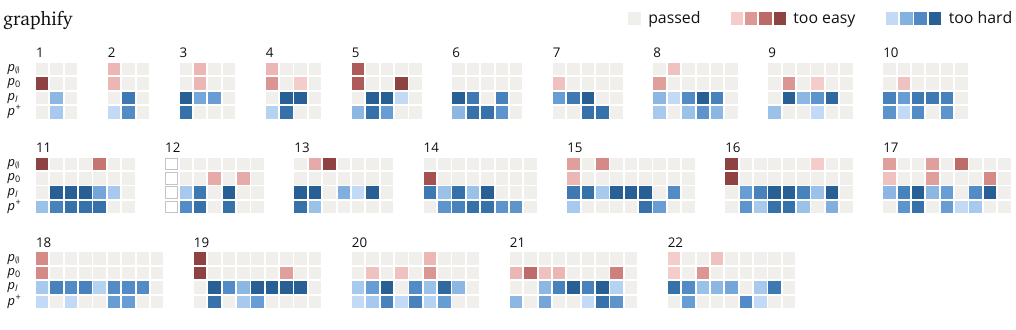}
\caption{Refinement trajectories of the 22 released graphify questions.}
\label{fig:refinement-grid-graphify}
\vspace{1.5em}
\includegraphics[width=\linewidth]{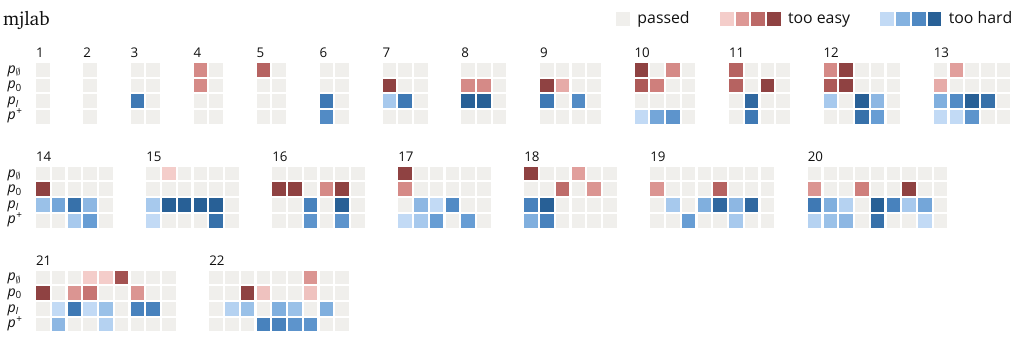}
\caption{Refinement trajectories of the 22 released mjlab questions.}
\label{fig:refinement-grid-mjlab}
\vspace{1.5em}
\includegraphics[width=\linewidth]{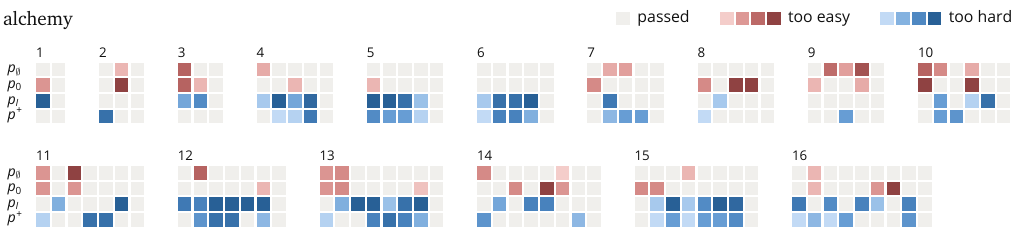}
\caption{Refinement trajectories of the 16 released alchemy questions.}
\label{fig:refinement-grid-alchemy}
\end{figure}

In Figures~\ref{fig:refinement-grid-dspy}--\ref{fig:refinement-grid-alchemy}, each block shows one question. Columns track versions from draft to acceptance, and rows show the four checks. Gray indicates a pass. Red marks a median of at least 30 for $p_{\emptyset}$ or $p_0$. Blue marks a median of at most 70 for $p_I$ or a maximum of at most 60 for $p^{+}$. Darker colors indicate larger deviations from the cutoff. Hollow cells indicate unavailable evaluation results. We order questions by version count and show restarted runs side by side under one number.

